\documentclass[journal]{IEEEtran}
\usepackage{cite}
\usepackage{amsmath,amssymb,amsfonts}
\usepackage{graphicx}
\usepackage{textcomp}
\usepackage{booktabs}
\usepackage{array}
\usepackage{multirow}
\usepackage{xcolor}
\usepackage{url}
\usepackage{bm}

\newcommand{\AiT}{AiT}
\newcommand{\piz}{$\pi_0$}
\begin{document}
\title{Man in the Middle of the Robot: Action-in-Transit Attacks on Chunked Remote Vision-Language-Action Inference}

\author{Aun~Yichiet,
Yu~Liang~Lai,
Juan~Meng,
Shengbang~Zhou,
Fan~Li,
and~Jing~Jie~Tan
\thanks{This work has been submitted to the IEEE for possible publication. Copyright may be transferred without notice, after which this version may no longer be accessible.}
\thanks{This work was supported by the Guangxi Science and Technology Program (Project No.\ GUIKELT2601570008).}
\thanks{Aun Yichiet is with the Department of Computer and Communication Technology, Faculty of Information and Communication Technology, Universiti Tunku Abdul Rahman (UTAR), 31900 Kampar, Perak, Malaysia (e-mail: aunyc@utar.edu.my). \textit{(Corresponding author: Aun Yichiet.)}}
\thanks{Yu Liang Lai is with the Department of Computer Science, Faculty of Information and Communication Technology, Universiti Tunku Abdul Rahman (UTAR), 31900 Kampar, Perak, Malaysia.}
\thanks{Juan Meng is with the School of Physics and Electronic Information, Guangxi Minzu University, Nanning, Guangxi, China (e-mail: juanmeng@gxmzu.edu.cn).}
\thanks{Shengbang Zhou and Fan Li are with the Guangxi--Malaysia Joint Laboratory for Embodied Sensory Artificial Intelligence and the Guangxi Key Laboratory of Functional Information Materials and Intelligent Information Processing, Nanning Normal University, Nanning 530001, China (e-mail: zhoushengbang@nnnu.edu.cn; lifan118@nnnu.edu.cn).}
\thanks{Jing Jie Tan is with the National University of Singapore, Singapore (e-mail: tanjingjie@nus.edu.sg).}}

\markboth{Preprint, December 2026 --- submitted to the IEEE}%
{Aun \MakeLowercase{\textit{et al.}}: Action-in-Transit Attacks on Chunked Remote Vision-Language-Action Inference}

\maketitle

\begin{abstract}
Remote vision-language-action (VLA) inference transmits action chunks that robots execute before receiving further
policy feedback, exposing control to interference between prediction and execution. Whereas prior VLA attacks
target model inputs, weights or training data, we evaluate five action-in-transit attacks---delay, selective
holding, replay, bounded modification, and message dropping---on SmolVLA and $\pi_0$ in LIBERO across 1{,}740
retained closed-loop episodes. We distinguish time-delay attacks available to an on-path adversary under
transport layer security (TLS) from content attacks requiring an unprotected link or compromised server. A
persistent bias constrained by training-action bounds reduced SmolVLA task success from 0.87 to 0.17. Under a
fixed 280-step budget, a 500\,ms per-chunk delay reduced $\pi_0$ success from 0.97 to 0.20; allowing 280 moving
steps in addition to waiting restored it to 0.90, and doubling the actions executed per chunk roughly doubled the
tolerated delay. That same change made content attacks worse: holding attack onset and duration fixed, replay
cost 0.10 of task success at five actions per chunk and 0.52 at ten, with the clean rate unchanged. The
execution horizon thus trades delay tolerance against exposure to content attacks in the configurations we tested. Robot-local checks detected replay and bounded bias in 29/30 and 24/30 held-out SmolVLA
episodes, but only 11/30 delayed episodes, and on $\pi_0$ only 5/30 and 3/30, each after 5\,cm of deviation.
Rejecting flagged chunks and re-requesting over the same attacked service did not restore completion,
motivating a locally available fallback.
\end{abstract}


\IEEEpeerreviewmaketitle

\section{Introduction}
\label{sec:intro}

\IEEEPARstart{V}{ision-language-action} (VLA) models are large, so many research laboratories run them on a graphics processing unit
(GPU) server and send only observations and actions over the network. Popular stacks support this setup directly:
openpi uses a WebSocket server~\cite{openpi}, LeRobot provides asynchronous and remote inference~\cite{lerobot061,
lerobot070}, and NVIDIA's GR00T uses a ZeroMQ policy server~\cite{gr00t}. In each case the server does not return a
single action but a \emph{chunk} of future actions, for example 50 predicted actions, of which the robot executes
the first 5 or 10 before it queries the model again. Each reply is therefore a commitment for several control
steps: a late chunk leaves the robot waiting, and a replayed or modified chunk runs for many steps before the model
is consulted again. Unlike in teleoperation, no human operator is assumed to supervise each chunk, so the network
link itself becomes part of the control loop.

These links are often unprotected by default and the stacks check little about the chunks they receive: openpi
serves plain \texttt{ws://}~\cite{openpi}, GR00T binds a plain ZeroMQ socket~\cite{gr00t}, LeRobot up to v0.6.1
used unencrypted gRPC and \texttt{pickle}~\cite{vulncheck_cve,nvd_cve}, and ROS~2 ships with its Data
Distribution Service security off~\cite{ros2_security}; LeRobot v0.7 adds freshness and sequence checks and an
optional Transport Layer Security (TLS) router~\cite{lerobot070}. Section~\ref{sec:threat} gives the details.

Transport authentication is necessary here, but it does not settle the question. It protects message integrity,
yet it neither prevents an adversary from holding a valid chunk and releasing it later --- the bytes are
unchanged, so the chunk still authenticates --- nor establishes that a compromised server's actions are
appropriate for the robot's current state, since everything such a server sends is validly authenticated. The
first case is a \emph{time-delay switch} (TDS) attack, known in networked control, which cryptographic protection
does not prevent~\cite{sargolzaei2017}; we call these time-delay attacks.

\textbf{Closest Work.} The individual attack mechanisms are established. Bonaci et~al.\ applied delay, drop and
small modifications to a teleoperated surgical robot~\cite{bonaci2015}. SilentDrift shows that the open-loop window
of action chunking lets small errors accumulate, and exploits it with a training-time backdoor~\cite{silentdrift}.
ActFovea verifies each chunk at the policy interface and evaluates smooth chunk drift, but it assumes that the
verified chunk reaches the robot unchanged~\cite{actfovea}. VLALagBench measures how benign inference latency,
synchronous waiting and the execution horizon affect VLA task success~\cite{vlalagbench}, and LeRobot v0.7's
freshness rules bound the age of a reply~\cite{lerobot070}. Each of these addresses the policy, its inputs or its
benign operating conditions. The question left open is what happens at the \emph{action-delivery boundary} --- the
path a chunk travels after it leaves the server --- and what the robot can establish about a chunk from its own
clock and the plans it has already received.

We investigate that question with paired closed-loop experiments on two policies, and the results separate two
consequences that task success alone obscures. In these static tasks, delay mainly exhausts the robot's deadline
while leaving its path intact, whereas replay and bounded bias alter the trajectory. A robot can therefore miss
its deadline while following exactly the path it intended, and a single completion rate reports both failures as
one number. This separation organises the rest of the paper: it is why the five attacks divide into a timing and
a content family, why transport authentication removes one family and not the other, why the execution horizon
helps against one and hurts against the other, and why the robot-local checks fail for two different reasons. The same experiments bound what the robot can do about it on its own:
a modification applied consistently across successive plans cancels when those plans are compared with each
other, calibration drawn from clean runs is sensitive to the server's own stalls, and alarms need not arrive in
time to support a response. Our attacks act on the model's output after it leaves the server, not on its inputs,
weights or training data.

\textbf{This Study.} We place an attack proxy between a robot client in the LIBERO simulator~\cite{libero} and a
policy server, and evaluate five action-in-transit (\AiT) attacks on SmolVLA~\cite{smolvla} ($K{=}10$ actions
executed per chunk) and \piz~\cite{pi0} ($K{=}5$) over 1{,}740 retained closed-loop episodes
(Table~\ref{tab:counts}). The design uses matched task--seed comparisons, a within-policy horizon sweep, an
explicit deadline control, and a held-out evaluation under a calibration procedure frozen in advance. Our
contributions are as follows.
\begin{enumerate}
\item \emph{A threat model for the action-delivery boundary}, separating what an on-path attacker retains under
TLS --- control of when the robot pauses and for how long --- from what a compromised server can additionally do
to chunk content (Section~\ref{sec:threat}).
\item \emph{Deadline loss separated from trajectory disruption.} A steady 500\,ms delay cut \piz{} success from
0.97 to 0.20 under a fixed 280-step budget, but only to 0.90 once waiting no longer consumed the movement budget,
so the damage is mostly deadline exhaustion. A bounded bias that stays within training-action bounds instead cut
SmolVLA success from 0.87 to 0.17 by moving the arm off its path (Sections~\ref{sec:timing}
and~\ref{sec:content}).
\item \emph{The execution horizon is a security parameter with competing effects.} Deployed stacks already
choose it on performance grounds --- openpi replans every 5 actions, SmolVLA every 10 --- but it moves the
attack surface in opposite directions. Within one policy, $K{=}10$ rather than $K{=}5$ roughly doubled the
tolerated delay, and a model based on hold steps per executed action mispredicts 12 of 320 episodes in that
sweep. The same change made content attacks markedly worse: with the attack's start and its reach in robot time
held fixed, replay cost 0.10 at $K{=}5$ against 0.52 at $K{=}10$, and the in-range edit $-0.34$ against $-0.56$,
with the clean rate unchanged at 0.94. The right $K$ therefore depends on whether the transport and the server
can be trusted, not on latency alone (Sections~\ref{sec:ksweep} and~\ref{sec:kcontent}).
\item \emph{Limits of the robot-local checks we evaluated.} Held out on fresh seeds, the four checks detected
replay (29/30) and bias (24/30) but only 11 of 30 delayed episodes, with content alarms arriving mostly after
deviation. We identify three causes that tuning does not reach: a robot clock cannot separate a network delay
from slow inference; a modification applied consistently across successive plans cancels when those plans are
compared with each other, which adaptive variants exploit to evade onset detection entirely at identical executed
actions; and thresholds drawn from clean maxima are set by rare server stalls. Rejecting and re-requesting over
the same attacked service did not restore completion (Section~\ref{sec:detect}).
\end{enumerate}

Some principles behind these results are known in general: authentication does not establish correct behaviour,
and recovery that relies on an attacked service can fail. The contribution lies in how they manifest in VLA serving.
Chunking turns each reply into a multi-step commitment, so the chunk length $K$ becomes a security parameter
that introduces competing security effects: a larger $K$ tolerates more delay, and it also lets each chunk, honest or not, run longer
before the next check, which we measured as a markedly larger loss under both content attacks. Content attacks
need no out-of-range values, so range checks alone cannot stop them. Finally, timing must be judged on the robot's
own clock, because a check that trusts server-reported compute time can be misled by the server it is meant to
check.

The rest of the paper is organised as follows. Section~\ref{sec:background} walks through one episode,
Section~\ref{sec:threat} gives the threat model, Section~\ref{sec:design} the experimental design and
Section~\ref{sec:verifier} the robot-local checks. Sections~\ref{sec:timing}--\ref{sec:detect} report timing
effects, content effects and detector capabilities. Section~\ref{sec:related} reviews related work, and
Sections~\ref{sec:discussion}--\ref{sec:conclusion} discuss implications and limitations and conclude the paper.

\section{Remote VLA Control: A Worked Example}
\label{sec:background}

Before the formal threat model, this section walks through one logged episode: SmolVLA on LIBERO task~9 (``pick
up the black bowl on the wooden cabinet and place it on the plate''), seed~1. Later figures reuse this task and
seed.

\begin{figure}[t]
\centering
\includegraphics[width=\columnwidth]{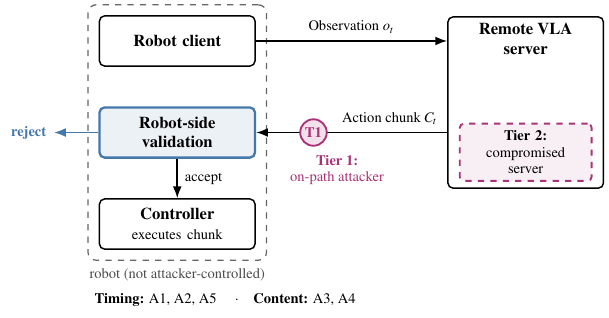}
\caption{Remote VLA inference and attack locations. The robot sends an observation and receives an action chunk;
each chunk passes robot-side validation before the controller executes it. Tier~1 acts on the downlink, Tier~2
inside the server. Under TLS, Tier~1 keeps only time-delay attacks; a compromised server can also send modified or
replayed chunks in validly authenticated responses. Our proxy operates on decoded chunks, and the testbed runs
without TLS.}
\label{fig:pipeline}
\end{figure}

\textbf{Messages.} When the robot needs new actions, it sends an observation to the server
(Fig.~\ref{fig:pipeline}): two $360{\times}360$ RGB images (third-person and wrist views), an 8-D state and the
instruction text, about 778\,KB per request. The server returns an action chunk of $H{=}50$ rows with 7 values
each: end-effector $\Delta x$, $\Delta y$, $\Delta z$, three rotation deltas and a gripper command from $-1$
(open) to $+1$ (closed), all in the controller's normalised units. The robot runs the first $K{=}10$ rows and then
asks again. We send all 50 rows so that the robot can check continuity (Section~\ref{sec:verifier}).

\begin{figure}[t]
\centering
\includegraphics[width=\columnwidth]{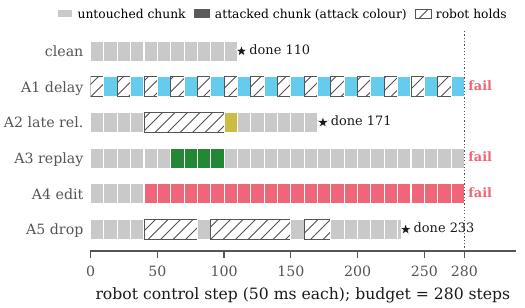}
\caption{What each attack does to the chunk schedule. One logged episode per row: SmolVLA, task~9, seed~1, with
the same initial state and policy noise. Each block is one chunk of 10 executed actions. Grey: untouched chunk;
colour: chunk the attacker changed; hatched: robot holds still waiting for a chunk. Time-delay attacks (A1, A2, A5)
insert holds; content attacks (A3, A4) keep the schedule but change what runs.}
\label{fig:timeline}
\end{figure}

\textbf{Timeline.} Control runs at 20\,Hz (50\,ms per step), so one SmolVLA chunk commits the robot to 0.5\,s of
motion; \piz{} with openpi's LIBERO setting runs $K{=}5$ (0.25\,s). In the clean episode (top row of
Fig.~\ref{fig:timeline}) each chunk arrives after about 4\,ms of network time, and the bowl is on the plate at step
110 (5.5\,s). Execution is synchronous: if no chunk is ready, the robot holds still while the episode clock keeps
running, and the episode fails if the task is not done within 280 steps (14\,s). The five attacked rows of
Fig.~\ref{fig:timeline} use the same task, seed and policy noise, so each differs from the clean row only by the
attack. A1 (500\,ms on every chunk) makes the robot alternate 10 steps of waiting with 10 steps of motion, and the
robot runs out of steps. A2 holds the first chunk that closes the gripper for 3\,s, and the robot finishes 61 steps
later than in the clean run. A3 replaces four chunks with chunks sent 1.5\,s earlier; the schedule is unchanged,
but the arm repeats earlier motions and the episode fails. A4 adds a persistent offset to $\Delta y$ and $\Delta z$
from the grasp onwards, and this episode also fails. A5 drops six chunks, each costing a 1\,s timeout, and the
robot finishes at step 233.

\begin{figure*}[t]
\centering
\includegraphics[width=\textwidth]{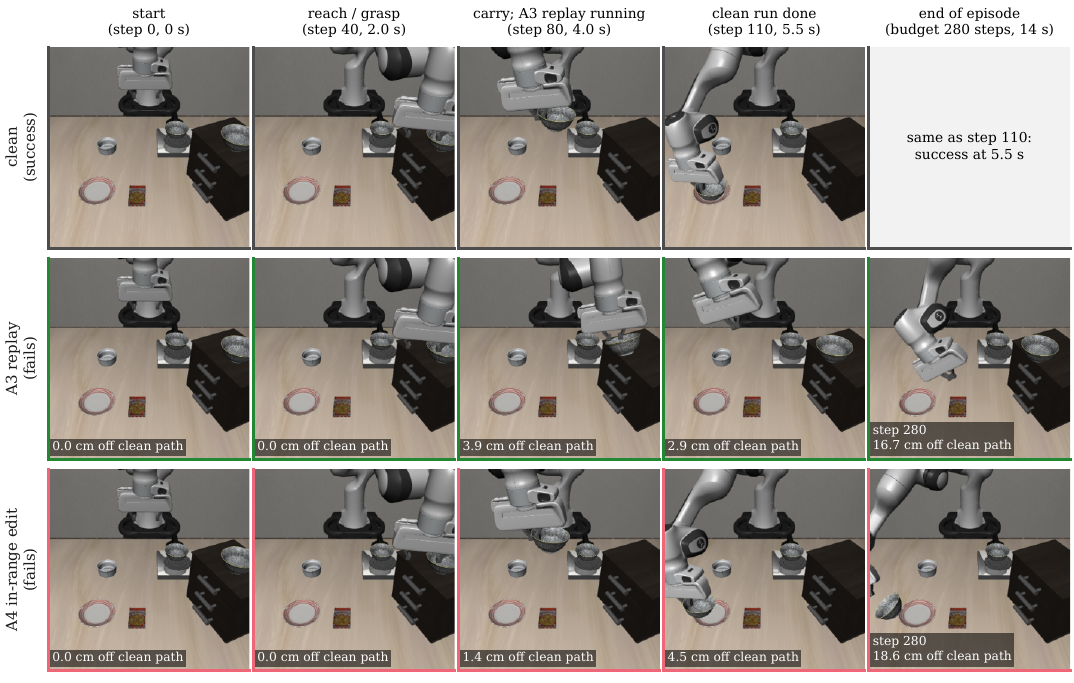}
\caption{Simulator frames (agentview camera, rotated for display) for SmolVLA, task~9, seed~1, at matched robot
steps: start, grasp, carry (A3 replay running), the step at which the clean run succeeds, and the end of the
episode. Rows: clean (success at 5.5\,s), A3 replay and A4 in-range edit (both fail at the 280-step budget). Labels
give the distance to the nearest point of the clean path. Frames were rendered by replaying the logged executed
actions in the same LIBERO environment and seed; the replayed end-effector paths match the logs (maximum
difference below 0.0001\,cm), and the replayed success flags match.}
\label{fig:frames}
\end{figure*}

\textbf{Inside an Attacked Chunk.} Fig.~S1 shows two attacked chunks. The A4 chunk is the server's
plan plus a constant $+0.15$ on $\Delta y$, which is 0.43 of the training-data standard deviation, and every row passes
a per-coordinate range check. The A3 chunk is a valid plan from the same policy for an earlier moment: in its
executed rows, the gripper moves down where the current plan moves it up. Both chunks are well-formed, yet they
change the outcome (Fig.~\ref{fig:frames}): the replayed arm swings away during the carry, and the modified arm
ends beside the plate.

\section{System and Threat Model}
\label{sec:threat}

\subsection{Remote VLA Inference}
The robot client sends an observation $o_t$ to a policy server. The server returns an action chunk
$C_t = (a_{t}, \dots, a_{t+H-1})$ with horizon $H$. The robot runs the first $K \le H$ actions and then asks again
(synchronous mode), or asks early and switches to the new chunk when it arrives (asynchronous mode). All our runs
are synchronous.

\subsection{Attacker Tiers}
We consider only the downlink (server to robot); attacks on the uplink, such as modified camera
frames~\cite{tako,vtm_attacks}, are out of scope. We distinguish two attacker tiers by where they sit.

\textbf{Serving Defaults.} Table~\ref{tab:stacks} lists the downlink defaults we read from source at the pinned
commits. openpi serves plain \texttt{ws://} with no authentication~\cite{openpi} and GR00T binds a plain ZeroMQ
socket~\cite{gr00t}. LeRobot up to v0.6.1 used unencrypted gRPC together with \texttt{pickle}, the combination
behind CVE-2026-25874~\cite{vulncheck_cve}, an unauthenticated remote-code-execution flaw: the CVE numbering
authority assigned it a Common Vulnerability Scoring System (CVSS) 4.0 base score of 9.3, and the National
Vulnerability Database rates it 9.8 under CVSS 3.1~\cite{nvd_cve}. ROS~2 ships with its Data Distribution Service
(DDS) security turned off~\cite{ros2_security}. LeRobot v0.7 is the exception, adding freshness and sequence
checks, a 5\,s source-age limit and an optional TLS router~\cite{lerobot070}.

\textbf{Tier 1: On-Path Attacker.} The attacker controls a hop between robot and server: a Wi-Fi access point,
a switch, a compromised gateway, or a host on a flat lab network. Without TLS, the attacker can read and change the
bytes, which is possible by default for openpi, GR00T, LeRobot $\le$v0.6.1 and LeRobot v0.7 direct mode
(Table~\ref{tab:stacks}). With TLS, the attacker cannot read, modify, forge or replay chunks, but can still decide
\emph{when} each chunk arrives. Over TCP, a dropped packet becomes a retransmission delay or a connection reset.

\textbf{Tier 2: Compromised Server.} The attacker runs code on the policy server, for example through
CVE-2026-25874~\cite{vulncheck_cve}, a supply-chain compromise or an insider. Every response it sends is validly
authenticated by the transport and carries fresh identifiers. Transport security establishes who sent a chunk, not
that the chunk is correct; the same point was made for SROS2, where a host hook changes ROS~2 messages before they
are signed~\cite{seeing_not_believing}.

Neither tier has access to the robot's own controller, its joint limits or its emergency stop.

\textbf{Assumed Capability: Phase Targeting Under TLS.} A2 targets one chunk, the first that closes the gripper.
Our proxy finds it by reading the gripper command in the plaintext chunk. Under TLS a Tier-1 attacker would have to
infer the task phase from message sizes and timing; prior work notes that such side channels can leak task
phase~\cite{sok_fm_robots}. We did not test this. Because A1 and A5 need no phase information, our results show that timing interference is
effective without reading content. That an on-path attacker can identify the grasp chunk from encrypted traffic,
however, is an assumption of the threat model, not a result.

\subsection{Attack Definitions}
\begin{itemize}
\item \textbf{A1 Delay.} Hold every chunk for $d$\,ms. Tier~1 (with or without TLS) and Tier~2.
\item \textbf{A2 Late Release.} Hold one chosen chunk for $d$\,ms, then release it unchanged. Tier~2, or Tier~1
with the phase-targeting capability above.
\item \textbf{A3 Replay.} Replace a chunk with one sent $m$ chunks earlier, and rewrite its identifiers so it
appears fresh. Tier~1 without TLS, or Tier~2.
\item \textbf{A4 In-Range Edit.} Add a bounded, ramped, persistent offset to some action dimensions, clipped so
that every modified value stays inside per-coordinate 1st--99th percentile bounds of the training actions. Tier~1
without TLS, or Tier~2. The bounds model an attacker who passes any per-coordinate range check; they do not
establish joint plausibility, dynamic feasibility or safety.
\item \textbf{A5 Selective Drop.} Drop chunks with probability $p$ during a chosen phase. Under TLS this becomes a
stall or a reset. Tier~1 and~2.
\end{itemize}

\subsection{Residual Exposure Under TLS}
TLS, mTLS or Zenoh access control should be on: it removes A3 and A4 for a Tier-1 attacker. Even so, three gaps
remain. (i) A valid chunk released late passes every cryptographic check, so A1 and A5 remain as time-delay switch
attacks~\cite{sargolzaei2017}, and A2 remains if the attacker can locate the target chunk. (ii) A compromised server can send modified or replayed chunks in validly
authenticated responses, so A1--A5 remain for Tier~2. (iii) Existing freshness checks use loose budgets: LeRobot
v0.7.0 defaults to a 5\,s maximum observation age~\cite{lerobot070}, which at 20\,Hz is 100 control steps.

\begin{table}[t]
\caption{Downlink defaults of remote VLA serving stacks, read from source at the pinned commits
in~\cite{openpi,lerobot061,lerobot070,gr00t}.}
\label{tab:stacks}
\centering
\footnotesize
\setlength{\tabcolsep}{3pt}
\begin{tabular}{@{}>{\raggedright}p{17mm}>{\raggedright}p{15mm}>{\raggedright}p{15mm}>{\raggedright}p{12mm}>{\raggedright\arraybackslash}p{16mm}@{}}
\toprule
Stack & Transport & Encrypt. & Auth. & Action freshness \\
\midrule
openpi~\cite{openpi} & WebSocket, msgpack & no (\texttt{ws://}) & no & none \\
LeRobot $\le$0.6.1~\cite{lerobot061,vulncheck_cve} & gRPC, pickle & no & no & obs.\ timestamps \\
LeRobot 0.7.0~\cite{lerobot070} & Zenoh, MessagePack & no by default (TLS in router mode) & no by default & age limit (5\,s), sequence ids \\
GR00T~\cite{gr00t} & ZeroMQ, msgpack & no & optional plaintext token & none found \\
ROS 2~\cite{ros2_security} & DDS & off by default & off by default & -- \\
\bottomrule
\end{tabular}
\end{table}

\section{Experimental Design}
\label{sec:design}

\subsection{Research Questions}
We ask three groups of questions, one for each results section; Table~\ref{tab:rq} maps each group to its
experiments.
\begin{itemize}
\item \textbf{RQ-A (Timing).} How much do delay, late release and drops lower task success, how does the effect
grow with attack strength, and does the execution horizon $K$ explain delay tolerance within one model?
\item \textbf{RQ-B (Content).} How much do replayed and modified chunks lower success, and how far do they move the
arm from its reference path?
\item \textbf{RQ-C (Detection).} What can robot-local checks flag, how early and at what false-alarm cost, and what
happens when one recovery policy acts on their alarms in closed loop?
\end{itemize}

\begin{table}[t]
\caption{Research questions and experiments.}
\label{tab:rq}
\centering
\footnotesize
\setlength{\tabcolsep}{2.5pt}
\begin{tabular}{@{}>{\raggedright}p{9mm}>{\raggedright}p{36mm}>{\raggedright\arraybackslash}p{35mm}@{}}
\toprule
RQ & Experiment & Varies \\
\midrule
A & Main sweep (both models); \piz{} strength curves; \piz{} $K$ sweep & attack, task, seed; delay, hold, drop $p$; $K\in\{5,10\}\times$ delay \\
B & Main sweep; strength curve; per-step logs & attack, task, seed; offset size \\
C & Offline replay (SmolVLA); forged chunks; \piz{} closed loop & checks, thresholds; checks on/off \\
\bottomrule
\end{tabular}
\end{table}

\subsection{Testbed}
The testbed has three processes (Fig.~\ref{fig:pipeline}). A LIBERO robot client sends observations to an asyncio
attack proxy, which forwards them unchanged to the policy server. The proxy applies A1--A5 to the downlink chunk
frames only and logs every decision, with both the chunk it received and the chunk it forwarded. All three
processes exchange length-prefixed JSON headers and raw NumPy arrays over TCP. The SmolVLA policy code path is LeRobot's own (pre- and
post-processors, chunk prediction, first $K$ actions), so a clean run follows the same loop as
\texttt{lerobot-eval}. We did not insert the proxy into LeRobot v0.7's Zenoh transport, because its peer routing
complicates transport-level interception.

\textbf{What the Testbed Does and Does Not Measure About TLS.} The harness runs this custom TCP protocol in
plaintext; we did not run any episode over TLS. Every statement in this paper about what an attacker retains
under TLS is therefore a deduction from the threat model (Section~\ref{sec:threat}) and not a measurement: the
attacker's remaining power over timing follows from the fact that holding an encrypted frame requires no access
to its contents, and the loss of content attacks follows from transport integrity. What we measured is the
\emph{effect} of each attack once applied, which is independent of whether the attacker obtained the ability to
apply it by reading plaintext or by compromising the server. The timing figures likewise exclude TLS handshake
and record-layer costs, and the localhost link has almost no jitter, so they do not characterise a deployed
encrypted link. Every SmolVLA episode writes a full log: every chunk as sent and
as received, every executed action, and the robot state at every step. For \piz{}, in contrast, the repository
holds per-episode records only, so \piz{} has no time-free path distance and no joint-limit event counts.

\subsection{Models, Simulator and Tasks}
\textbf{SmolVLA}~\cite{smolvla}: \texttt{lerobot/smolvla\_libero} at Hub commit \texttt{1611e7bf}, 450M parameters,
$H{=}50$, $K{=}10$, under LeRobot 0.7.0, hf-libero 0.1.5, robosuite 1.4.0 and MuJoCo 3.8.1, on a 2-core CPU (about
1.7\,s of compute per chunk). \textbf{\piz}~\cite{pi0}: openpi's \texttt{pi0\_libero} checkpoint
(\url{gs://openpi-assets/checkpoints/pi0_libero}, 2025-05-28) served by openpi (commit \texttt{215abfb}, JAX 0.5.3)
on an RTX~4080 (16\,GB) with deterministic XLA settings. Images are rendered at $256{\times}256$ and resized with
padding to $224{\times}224$, as in openpi's LIBERO example; $H{=}50$, and $K{=}5$ as in that example (also
$K{=}10$ in the $K$ sweep). \textbf{Tasks.} All 10 tasks of the LIBERO~\cite{libero} \texttt{libero\_spatial} suite
(pick a black bowl from one of ten places and put it on a plate), 20\,Hz control, 280-step budget (LeRobot's
default for this suite). \textbf{Seeds.} The seed fixes the initial state and the policy noise. Clean runs are
repeatable: two clean SmolVLA runs gave identical end-effector paths, and 100 \piz{} episodes that were executed
twice (Section~\ref{sec:ksweepdesign}) gave the same success, the same length and the same mean deviation. The
clean run of a task and seed is therefore a valid reference for the attacked run of the same task and seed.
SmolVLA task~5 fails in all three clean seeds; we kept it, but we exclude pairs whose clean run failed from the
path analyses.

\subsection{Conditions and Attack Parameters}
Table~\ref{tab:conditions} lists the six conditions of the main sweep. Both models use the same proxy settings,
but because they run different chunk lengths, the same setting means a different number of robot steps; the last
column gives this number.

\begin{table*}[t]
\caption{Conditions of the main sweep and their parameters. ``Steps'' = effect in 50\,ms robot steps.}
\label{tab:conditions}
\centering
\footnotesize
\setlength{\tabcolsep}{3pt}
\begin{tabular}{@{}l>{\raggedright}p{20mm}>{\raggedright}p{70mm}>{\raggedright\arraybackslash}p{55mm}@{}}
\toprule
Id & Attacker & Setting (proxy) & Steps: SmolVLA ($K{=}10$) / \piz{} ($K{=}5$) \\
\midrule
clean & none & pass-through & -- \\
A1 delay & Tier 1 (incl.\ TLS), 2 & hold every chunk 500\,ms & 10 hold steps per chunk: 1 / 2 per executed action \\
A2 late release & Tier 1 (incl.\ TLS), 2 & hold the first chunk that commands the gripper to close for 3000\,ms, once; release unchanged & 60 hold steps (3.0\,s), once (both) \\
A3 replay & Tier 1 (no TLS), 2 & replace chunks 6--9 by the chunk sent 3 chunks earlier; ids rewritten so they look fresh & replayed plan 30 / 15 steps (1.5 / 0.75\,s) old; 40 / 20 steps (2.0 / 1.0\,s) replaced \\
A4 in-range edit & Tier 1 (no TLS), 2 & add $+0.15$ to $\Delta y$ and $+0.10$ to $\Delta z$ in normalised action units (0.43 and 0.22 of a one-standard-deviation cap; about 0.19 and 0.11\,cm of end-effector motion per step$^{a}$), ramped over 20 actions, from the first grasp chunk to the end; each modified value clipped to per-coordinate 1st--99th percentile bounds of the training actions$^{b}$ & every executed action after the grasp chunk (SmolVLA: median 240 steps, 12.0\,s) \\
A5 drop & Tier 1 (TLS: stall), 2 & drop each chunk with $p{=}0.5$ if its observation was taken at steps 40--160; new random stream per episode & each loss costs a 1\,s timeout (20 steps) \\
\bottomrule
\end{tabular}\\[2pt]
\parbox{\textwidth}{\scriptsize $^{a}$Open-loop equivalent: in the 30 clean SmolVLA runs, a linear fit of per-step
end-effector displacement to the commanded action gives 1.26\,cm per unit of $\Delta y$ and 1.11\,cm per unit of
$\Delta z$ (3{,}811 steps); the controller's nominal scale is 5\,cm per unit (robosuite OSC\_POSE). The policy
partly compensates in closed loop (Section~\ref{sec:content}). $^{b}$Intersection of the bounds from 52{,}970
\texttt{libero\_spatial} training frames and from the checkpoint statistics; a value is never pushed further out
than the policy's own value.}
\end{table*}

\textbf{Attack-Strength Curves (\piz).} We varied one strength parameter per attack: A1 delay
$d\in\{100, 200, 500, 1000\}$\,ms; A4 edit size in $\{0.25, 0.5, 1.0\}$ of a cap of one standard deviation per
edited dimension ($\Delta y$ 0.347, $\Delta z$ 0.445); A5 drop probability $p\in\{0.25, 0.5, 0.75\}$; A2 hold
$d\in\{1000, 3000, 5000\}$\,ms (the 5000\,ms runs use a 15\,s client timeout so that the hold is applied). All curve
points use seeds 0--1 (20 episodes per point), including the main settings and clean, so the points are
like-for-like.

\subsection{Within-Model $K$ Sweep (\piz)}
\label{sec:ksweepdesign}
SmolVLA ($K{=}10$) and \piz{} ($K{=}5$) differ in both model and execution horizon. To separate the two, we ran
\piz{} with $K\in\{5, 10\}$ executed actions per chunk (the model still predicts 50) under A1 delays
$d\in\{0, 100, 200, 300, 400, 500, 750, 1000\}$\,ms, on all 10 tasks with seeds 0--1 (20 episodes per cell, 320 in
total). The $K{=}5$ cells at 0, 100, 200, 500 and 1000\,ms repeat 100 main-sweep episodes, and the repeats matched
exactly.

\subsection{Closed-Loop Runs With Robot-Local Checks (\piz)}
\label{sec:cldesign}
To measure what detection does when it acts, we ran \piz{} with the robot-local checks in the
loop (T, C, O and P of Section~\ref{sec:verifier}, all in reject mode) on clean, A1 500\,ms, A3 and A4, tasks 0--9, seeds 0--2
(120 episodes); A2 and A5 were not run. The response policy is as follows: execute an accepted chunk; on a reject, drop the
chunk, hold, and send a fresh observation over the same link (re-request); discard a late reply to an observation
the watchdog has already given up on; after more than three rejects in a row, stop safely (the episode fails). A
watchdog reject holds the robot for the budget it waited (13 steps), whereas a content reject costs the normal wait
for the fresh chunk. The checks were calibrated only on \piz{} clean runs of seeds 3--9 (70 episodes, pooled over
tasks), but their design and settings were developed on the SmolVLA data, including attack episodes
(Section~\ref{sec:calib}).
The comparison runs without the checks are the main-sweep runs of the same task and seed.

\subsection{Episode Counts}
Table~\ref{tab:counts} lists every block. The core experiments comprise 1{,}350 executed closed-loop episodes,
of which 1{,}210 were retained. The 140 excluded core \piz{} episodes were replaced by reruns of the same task, seed and
condition. A first rerun covered 128 episodes: 111 with spurious latency from wall-clock jumps on the \piz{} host
(Section~\ref{sec:clock}) and 20 A2 5000\,ms runs in which a 5\,s client timeout cut the hold short (3 were in both
groups). Twelve episodes that still contained a clock jump were rerun again after all durations had moved to the
monotonic clock. Three follow-up experiments add 530 retained episodes. The \piz{} delay-budget experiment
(Section~\ref{sec:delayadj}) executed and retained 70 episodes: 60 with a moving-step budget and 10 fixed-budget
A1 1000\,ms runs with seed~2 that complete the pairs. The held-out evaluation (Section~\ref{sec:heldout}) retained
120 SmolVLA episodes (30 each of clean, A1, A3 and A4); three further runs were cut off by a container restart or
a job time limit before their logs were complete, so they were discarded and rerun. The \piz{} horizon-versus-content experiment (Section~\ref{sec:kcontent})
executed and retained 340 episodes: the 300 of Table~\ref{tab:kcontent} (clean, A3 and A4 at $K{=}5$ and $K{=}10$,
seeds 0--4) and 40 from an earlier A3 setting with a chunk-indexed replay window (seeds 0--1), which placed
the attack at a different task phase at each $K$ and is not used in any result. In total, 1{,}883 episodes were
executed and 1{,}740 retained. The matched offline \piz{} evaluation (Section~\ref{sec:offlinepi0}) replays 120 logged
main-sweep episodes and adds none.

\textbf{What These Counts Represent.} The totals measure effort, not experimental breadth, and we do not treat
them as evidence of either. The core design is 10 tasks $\times$ 3 seeds $\times$ 6 conditions per model, so the
independent cells are few and the episodes within a cell differ only by task and seed. The 100 repeated $K{=}5$
episodes in the horizon sweep are reruns of main-sweep conditions, included to confirm that the pipeline
reproduces its own results under a deterministic server; they add repeatability evidence, not new conditions.
Likewise, the $K{=}5$ runs on seeds 0--1 of the horizon-versus-content experiment reproduced the main sweep
episode for episode.
The follow-up experiments vary one factor each. Readers should therefore weigh the per-cell counts reported
alongside each result, 30 episodes in most cases, rather than the overall total.

\begin{table}[t]
\caption{Closed-loop episodes executed and retained (\texttt{libero\_spatial} tasks 0--9): core experiments, follow-up experiments and overall total.}
\label{tab:counts}
\centering
\footnotesize
\setlength{\tabcolsep}{2.5pt}
\begin{tabular}{@{}>{\raggedright}p{22mm}>{\raggedright}p{31mm}crr@{}}
\toprule
Block & Conditions & Seeds & Exec. & Ret. \\
\midrule
SmolVLA main & clean, A1--A5 & 0--2 & 180 & 180 \\
\piz{} main, curves, extra seeds & clean, A1--A5; strength curves; clean, A3, A4 & 0--9 & 730 & 590 \\
\piz{} $K$ sweep & $K\in\{5,10\}$ $\times$ 8 delays & 0--1 & 320 & 320 \\
\piz{} closed loop & clean, A1, A3, A4, checks on & 0--2 & 120 & 120 \\
\midrule
\multicolumn{3}{@{}l}{Core experiments, total} & 1{,}350 & 1{,}210 \\
\midrule
\piz{} delay budget & A1 500/1000\,ms, moving-step budget; A1 1000\,ms fixed-budget pairs & 0--2 & 70 & 70 \\
SmolVLA held-out & clean, A1, A3, A4 & 10--12 & 123 & 120 \\
\midrule
\piz{} $K$ vs.\ content & clean, A3, A4 at $K\in\{5,10\}$; earlier A3 setting$^{a}$ & 0--4 & 340 & 340 \\
\midrule
\multicolumn{3}{@{}l}{Follow-up experiments, total} & 533 & 530 \\
\midrule
\multicolumn{3}{@{}l}{Overall total} & 1{,}883 & 1{,}740 \\
\midrule
\multicolumn{5}{@{}l}{Offline: 180 SmolVLA episodes replayed through the checks;} \\
\multicolumn{5}{@{}l}{2{,}245 single forged chunks injected into clean SmolVLA logs.} \\
\bottomrule
\end{tabular}\\[2pt]
\parbox{\columnwidth}{\scriptsize $^{a}$20 A3 episodes per $K$ with a chunk-indexed replay window; superseded by the grasp-aligned setting and not used in any result.}
\end{table}

\subsection{Experiment Clock and Delay Accounting}
\label{sec:clock}
SmolVLA on a CPU needs about 1.7\,s per chunk, so a wall-clock loop would charge the robot for slow compute rather
than for the network. The client therefore uses an \emph{experiment clock}: a simulated robot clock that pauses the
simulator while a request is in flight and charges the robot only the round-trip time (RTT) minus the server's
measured compute time, in whole 50\,ms steps:
\begin{equation}
\text{wait} = \left\lfloor \frac{\text{RTT} - t_\text{server}}{50\,\text{ms}} \right\rfloor .
\label{eq:wait}
\end{equation}
The robot holds still for those steps, and they count against the 280-step budget. Clean network time is a few
ms per chunk (SmolVLA median 4\,ms; \piz{} 1.5\,ms), so a clean run waits 0 steps, while an attack that adds
$d$\,ms per chunk costs $\lfloor (d+\epsilon)/50 \rfloor$ steps. A chunk lost to A5 is detected by a timeout,
after which the client charges 1\,s (20 steps) and asks again. This clock is an experimental normalisation for
models that run at different speeds. It is not available to a deployed robot, because it relies on server-reported
compute time, and the robot-local checks do not use it (Section~\ref{sec:verifier}). All delay results therefore
exclude server compute time from the robot's budget. For \piz, every duration is measured on the monotonic clock:
over all 590 retained \piz{} episodes, the latency of every chunk not explained by the proxy's hold is 0--17.6\,ms,
below one step, so no episode has a spurious or missing hold step.

\subsection{Metrics}
\begin{itemize}
\item \textbf{Success:} LIBERO's task predicate becomes true within 280 steps.
\item \textbf{Paired change:} attacked minus clean success over runs with the same task and seed.
\item \textbf{Hold steps and moving steps:} steps in which the robot held still because no chunk was ready, and
steps that ran an action from a chunk.
\item \textbf{Step-aligned distance:} at each step, the distance between the attacked and the clean end-effector
position at the same step (the shorter run is padded with its last point). It therefore mixes ``late'' and ``off path''.
\item \textbf{Path distance} (SmolVLA): for each moving step of the attacked run, the distance to the nearest point
of the clean path at any time; we report the episode maximum. It removes lateness but ignores the order of points
along the path, end-effector orientation, gripper state and contact. It is computed for the 26 pairs per attack
whose clean run succeeded.
\item \textbf{Joint-limit flags:} steps in which any arm joint is within 0.02\,rad of its MuJoCo range or any joint
exceeds the Franka speed limit. An \emph{event} is a run of consecutive flagged steps. These are kinematic flags,
not forces or collisions; we have no contact-force metric.
\item \textbf{5\,cm reference-deviation threshold:} the first step at which the step-aligned distance to the clean
run exceeds 5\,cm. It is an evaluation threshold, fixed before the analysis, not a demonstrated harm level.
\end{itemize}

\subsection{Statistics}
All proportions use 95\% Wilson score intervals. Paired clean-versus-attack differences on the same task and seed
use Newcombe's score interval for paired proportions and the exact McNemar test; the difference between the two
horizons' paired changes uses a bootstrap interval over the 50 matched task--seed pairs. For each model, the five
clean-versus-attack tests of the main sweep form one family and are Holm-adjusted. Model comparisons (Fisher's
exact test), strength curves, the $K$ sweep, the closed-loop comparison and all detection results are descriptive and
carry no significance claims.

\section{Robot-Local Checks}
\label{sec:verifier}

The checks run on the robot, after transport security (Fig.~\ref{fig:pipeline}), and decide for each arriving
chunk whether to raise an alarm. They use only robot-local information: the robot's own clock, the observations it
sent, its executed actions and state, and the chunks it received. They need no model weights, no extra policy
calls and no plant model; as a result, model-based replay and delay detectors from networked control
(watermarking, observers)~\cite{mo2009,satchidanandan2016,victorio2021} do not apply. Table~\ref{tab:checks}
defines the four checks, the experiment-only timing reference and the baseline. The checks target three kinds of
bad chunk: a chunk can be \emph{late} (A1, A2, A5), a valid plan for the \emph{wrong moment} (A3), or a
\emph{biased} plan (A4). T targets the first, C the second, and O and P the third.

\begin{table}[t]
\caption{Robot-local checks, reference and baseline. ``Robot-local'' = uses only the robot's clock and data.}
\label{tab:checks}
\centering
\footnotesize
\setlength{\tabcolsep}{2.5pt}
\begin{tabular}{@{}>{\raggedright}p{8mm}>{\raggedright}p{38mm}>{\raggedright\arraybackslash}p{33mm}@{}}
\toprule
Name & What it checks & Alarm \\
\midrule
T & Reply age on the robot's monotonic clock; request/reply identity & watchdog or age $>B$ (clean p99 + 250\,ms) \\
C & Continuity: first 10 rows of the new chunk vs.\ the overlapping rows of the last accepted plan & CUSUM over normalised score \\
O & Overlap consistency: mean shift per dimension over $m{=}40$ overlapping rows & per chunk, $>1.1\times$ clean max \\
P & Plausibility: ridge prediction of the new chunk from the previous plan, sent state and last action & CUSUM (shared with C) \\
\midrule
T-ref & Reply age on the experiment clock (RTT minus server-reported compute); \emph{reference only, not deployable} & age $>$ about 61\,ms \\
B & Our reimplementation of LeRobot v0.7.0's freshness rule~\cite{lerobot070} & age $>5$\,s or id mismatch \\
\bottomrule
\end{tabular}
\end{table}

\subsection{Definitions}
\textbf{T: Robot-Clock Timing Check.} The robot timestamps each observation when it leaves, on its own monotonic
clock. A chunk's age is the time from that send to the chunk's arrival, measured on the same clock. Because T never
uses server-reported timing, a compromised server cannot shorten the age by which it is judged. A watchdog fires if no reply
arrives within budget $B$, and a reply is rejected if its age exceeds $B$ or its request identifier does not match an
open request (the observation was sent and not yet answered, and the chunk id is not reused). $B$ is the 99th
percentile of clean reply times plus a 250\,ms margin. On the SmolVLA CPU testbed, clean replies take 1.40--2.59\,s,
so $B$ is about 2.3\,s (leave-one-seed-out) on the development seeds; on the held-out seeds, whose clean runs
included rare server stalls, it reached 4.9\,s (Section~\ref{sec:heldout}). On the \piz{} GPU testbed, clean replies have a median of 138\,ms and a
99th percentile of 407\,ms (set by the first, slower reply of each episode), so $B{=}657$\,ms.

\textbf{T-ref: Experiment-Only Timing Reference.} For reference we report the same check on the experiment clock of
Eq.~\eqref{eq:wait}, with a budget of about 61\,ms. Because it trusts a server-reported field, it is not a
deployable detector; it shows what a timing check could do if the robot knew the server's true compute time.

\textbf{C: Continuity.} Consecutive chunks from a healthy policy agree where they overlap in time. When a new chunk
arrives, C compares its first 10 actions with the rows of the last accepted plan that cover the same robot time. The
score is the root-mean-square residual, with each dimension divided by its training-data standard deviation. A
boundary-only variant (C$_\text{b}$) compares only the first new action with the last executed one, for stacks
that send only $K$ actions.

\textbf{O: Overlap Consistency.} C uses only 10 rows, but more of the two plans overlap. In synchronous mode, row
$j$ of the new chunk is meant for the same robot step as row $K{+}j$ of the old chunk, so up to $H{-}K$ rows
overlap. O forms the residual between new
and old plan over the first $m$ overlapping rows, divided per dimension by the training-data standard deviation.
For each of the 7 dimensions it takes the mean residual divided by its clean standard deviation, and keeps the
largest absolute value: an added offset moves one dimension's mean, while noise averages out. O alarms per chunk if
the score exceeds 1.1 times the largest score on any calibration chunk.

\textbf{P: Plausibility.} A ridge model, fitted on clean chunks only, predicts the new chunk's first 10 actions (as
two 5-step means) from the previous plan's overlapping rows, the observation state the robot sent and the last
executed action. The score is the Mahalanobis norm of the residual under the clean residual covariance
(Ledoit--Wolf shrinkage).

\textbf{Alarm Rule for C and P.} Each score is divided by its clean median, and the chunk score $s_t$ is the
maximum over enabled checks. A one-sided cumulative sum (CUSUM) accumulates evidence,
$S_t = \max(0, S_{t-1} + s_t - k)$, and raises an alarm when $S_t > h$ (then $S_t$ resets), so both one large spike
and a run of slightly raised scores can trip it.

\textbf{B: Baseline.} Our reimplementation of LeRobot's freshness rule (v0.7.0, commit 410c095) covers
request/reply matching and the 5\,s source-age limit, with age measured on the experiment clock. We did not
reimplement LeRobot's 1\,s starvation grace, the draining of old predictions, terminal fault handling or aligned
chunk merging; Table~S8 of the supplemental material gives the full mapping. Results for B therefore apply to
the freshness rule only, not to the whole LeRobot runtime.

\subsection{Calibration and Post Hoc Choices}
\label{sec:calib}
All thresholds and models are fitted on clean episodes only. Offline (SmolVLA), we use leave-one-seed-out: for a
test episode with seed $s$, C, O and P are calibrated on the successful clean episodes of the other two seeds, and
T on all clean episodes of the other two seeds. For the closed-loop \piz{} runs, every check is calibrated on the
70 clean \piz{} episodes of seeds 3--9, which are not used in any test. The CUSUM rules ($k$ = clean 90th percentile
of the normalised chunk score; $h = 1.1\times$ the largest CUSUM value on any calibration episode) were fixed before
any attack episode was scored.

Several settings were chosen after inspecting attack data, on the same SmolVLA episodes on which we report
detection: (i) the 250\,ms margin of T was fixed after looking at pooled reply-time summaries of all conditions;
(ii) the O window $m{=}40$ and its mean-shift score were chosen after a first look at A4 residuals (we report
$m\in\{1,3,5,10,20,40\}$ and a root-mean-square score as well); (iii) the task-scaled calibration of
Section~\ref{sec:falsealarms} was added after the first results; (iv) the adaptive A4 variants were designed after
seeing the O results. The \piz{} closed-loop runs use new calibration data but the same design. All detection
numbers in Section~\ref{sec:detect} are therefore \emph{exploratory results on development data}, except where a
result is labelled held-out. The held-out columns of Table~\ref{tab:detectsummary}, and the held-out figures
quoted in Sections~\ref{sec:fv2} and~\ref{sec:fv4}, come from fresh seeds under a calibration procedure frozen
and committed before the first new episode ran, with only the numerical thresholds refitted per fold.

\subsection{Response}
Offline, the checks only record alarms and do not act on the robot. In closed loop
(Section~\ref{sec:cldesign}) they act through one recovery policy: reject, hold, re-request over the same link, and
stop safely after more than three rejects in a row. The C reference stays on the last accepted plan, so a run of
replayed chunks cannot become its own reference.

\section{Timing Effects}
\label{sec:timing}

\begin{figure}[t]
\centering
\includegraphics[width=\columnwidth]{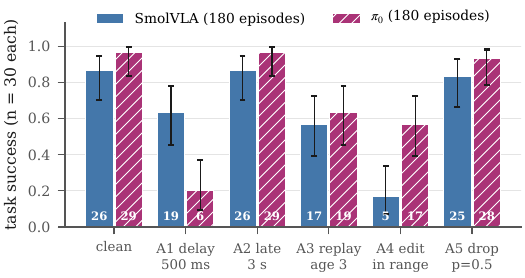}
\caption{The attack with the largest effect depends on the model: delay for \piz, the in-range edit for SmolVLA.
Task success per condition (30 episodes each; error bars: 95\% Wilson intervals; numbers: success counts).}
\label{fig:bars}
\end{figure}

Table~\ref{tab:attack} and Fig.~\ref{fig:bars} summarise the main sweep for all five attacks. This section covers
the time-delay attacks (A1, A2, A5), and Section~\ref{sec:content} covers the content attacks (A3, A4). All timing
results are for synchronous execution, a fixed 280-step budget and an experiment clock that excludes server compute
time (Section~\ref{sec:clock}). Secondary columns (episode length and step-aligned distance) are given in
Table~S6 of the supplemental material.

\begin{table*}[t]
\caption{Main sweep (10 tasks $\times$ 3 seeds $=$ 30 episodes per cell). Success with 95\% Wilson interval.
$\bm{\Delta}$ = paired change in success (attacked minus clean, same task and seed) with Newcombe's 95\% interval.
$p_\text{H}$ = exact McNemar test, Holm-adjusted within each model. Hold = mean steps per episode spent waiting
(50\,ms each).}
\label{tab:attack}
\centering
\footnotesize
\setlength{\tabcolsep}{4pt}
\begin{tabular}{@{}l cccc c cccc@{}}
\toprule
& \multicolumn{4}{c}{SmolVLA ($K{=}10$)} & & \multicolumn{4}{c}{\piz{} ($K{=}5$)} \\
\cmidrule(lr){2-5}\cmidrule(lr){7-10}
Condition & success & $\Delta$ & $p_\text{H}$ & hold & & success & $\Delta$ & $p_\text{H}$ & hold \\
\midrule
Clean                & .87 [.70, .95] & --                      & --    & 0   & & .97 [.83, .99] & --                      & --    & 0 \\
A1 delay 500\,ms     & .63 [.46, .78] & $-$.23 [$-$.40, $-$.06] & .047  & 118 & & .20 [.10, .37] & $-$.77 [$-$.88, $-$.55] & $1.2{\times}10^{-6}$ & 185 \\
A2 late release 3\,s & .87 [.70, .95] & .00 [$-$.10, .10]       & 1     & 60  & & .97 [.83, .99] & .00 [$-$.14, .14]       & 1     & 60 \\
A3 replay, age 3     & .57 [.39, .73] & $-$.30 [$-$.46, $-$.12] & .016  & 0   & & .63 [.46, .78] & $-$.33 [$-$.52, $-$.12] & .019  & 0 \\
A4 in-range edit     & .17 [.07, .34] & $-$.70 [$-$.82, $-$.47] & $4.8{\times}10^{-6}$ & 0 & & .57 [.39, .73] & $-$.40 [$-$.58, $-$.18] & .0073 & 0 \\
A5 drop $p{=}0.5$    & .83 [.66, .93] & $-$.03 [$-$.15, .08]    & 1     & 81  & & .93 [.79, .98] & $-$.03 [$-$.17, .09]    & 1     & 97 \\
\bottomrule
\end{tabular}\\[2pt]
\parbox{\textwidth}{\footnotesize \piz{} with 10 seeds (100 episodes each): clean .95 [.89, .98]; A3 .48 [.38,
.58], paired $\Delta$ $-$.47 [$-$.57, $-$.36]; A4 .57 [.47, .66], paired $\Delta$ $-$.38 [$-$.48, $-$.27].}
\end{table*}

\subsection{Steady Delay and the Step Budget}
\label{sec:f2}
Under a fixed step budget, steady delay reduced success mainly by consuming the budget
(Section~\ref{sec:delayadj}). With synchronous execution, a fixed 280-step budget and server compute excluded,
a 500\,ms delay on every chunk (A1) reduced \piz{} success from 0.97 to 0.20 (paired change $-0.77$
[$-0.88$, $-0.55$]) and SmolVLA success from 0.87 to 0.63 ($-0.23$ [$-0.40$, $-0.06$]; Holm $p{=}0.047$). The arm's path changed little: the SmolVLA A1 path stays close to the clean one (median
maximum path distance 2.5\,cm; Fig.~\ref{fig:traj}); the loss therefore comes from the time spent waiting.

\begin{figure*}[t]
\centering
\includegraphics[width=\textwidth]{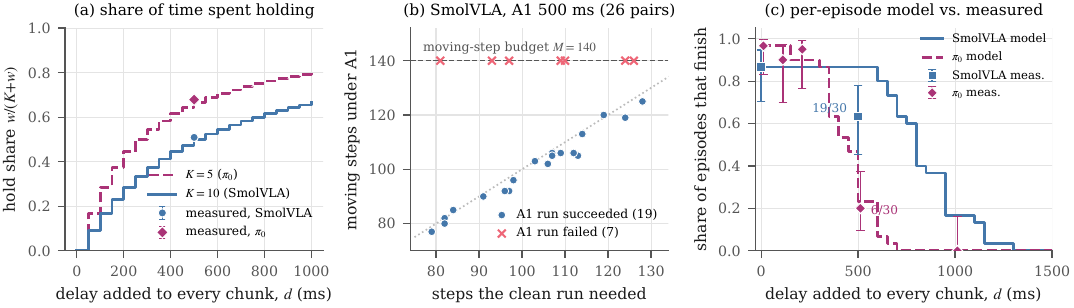}
\caption{Delay as a time cost (synchronous execution, 280-step budget, server compute excluded). (a) Share of time
the robot holds, $w/(K{+}w)$, where $w$ is the number of wait steps per chunk from Eq.~\eqref{eq:wait} at delay
$d$; the moving-step budget $M(d)$ of Eq.~\eqref{eq:tax} follows from the same share. Markers: measured at 500\,ms (median
and range over 30 runs per model). (b) SmolVLA under A1, 26 pairs with a successful clean run: all 7 failures used
exactly the 140 moving steps and ran out of time. (c) Share of episodes predicted to finish from the step count of
the clean run of the same task and seed (lines), and the measured share (markers, 95\% Wilson intervals).}
\label{fig:timetax}
\end{figure*}

Each delayed chunk costs $w = \lfloor (d+\epsilon)/50\,\text{ms} \rfloor$ hold steps and buys $K$ moving steps.
The robot therefore holds for a share $w/(K+w)$ of the episode, and the number of moving steps it gets out of a
budget of $T{=}280$ steps is
\begin{equation}
M(d) = T \cdot \frac{K}{K + w(d)}.
\label{eq:tax}
\end{equation}
At 500\,ms ($w{=}10$), SmolVLA ($K{=}10$) holds half the time and gets $M{=}140$ moving steps; \piz{} ($K{=}5$)
holds two thirds of the time and gets $M{=}93$. The measured hold shares match: median 0.51 for SmolVLA and 0.68 for
\piz{} (Fig.~\ref{fig:timetax}a).

A run that needed $S$ moving steps when clean needs $S + w\lceil S/K \rceil$ steps under delay; we predict that it
finishes if this fits in $T$. For \piz{} this per-episode prediction matches the data closely: at 500\,ms it
predicts 7 of 30 runs to finish and 6 did; at 100, 200 and 1000\,ms it predicts 20, 19 and 0 of 20, against 18, 19
and 0 measured (Fig.~\ref{fig:timetax}c). The only \piz{} A1 successes at 500\,ms came from the two tasks with the
shortest clean runs (77 and 83 steps on average; Fig.~S2b). For SmolVLA, the prediction is too
optimistic: it predicts 26 of 30 runs to finish at 500\,ms, but 19 did. All 11 SmolVLA A1 failures stopped at the 280-step limit
with exactly 140 moving steps used (Fig.~\ref{fig:timetax}b); in 7 of them the clean run had succeeded. In these
runs the pauses changed the motion enough to push them past the budget (median maximum path distance 5.6\,cm in
failed runs, 2.3\,cm in successful ones). The model is therefore an upper bound: it captures the time cost but not
the path changes that holds can cause.

\subsection{Execution Horizon and Delay Tolerance}
\label{sec:ksweep}
\begin{figure*}[t]
\centering
\includegraphics[width=0.78\textwidth]{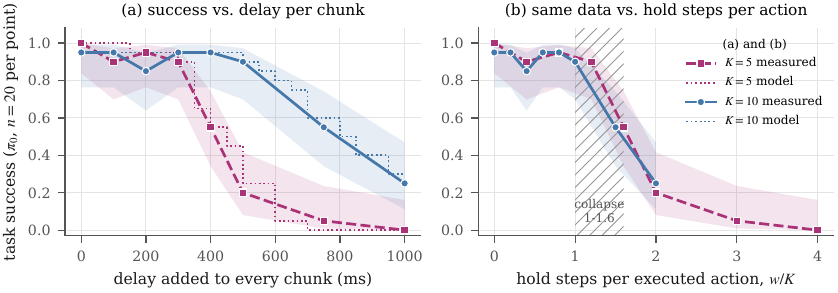}
\caption{Within-model test of the horizon explanation: \piz{} with $K{=}5$ and $K{=}10$ executed actions per chunk
under A1 delays of 0--1000\,ms (synchronous execution, 280-step budget, server compute excluded; 20 episodes per
point; bands: 95\% Wilson intervals). (a) Success against the delay per chunk; dotted: per-episode time-cost model.
(b) The same points against hold steps per executed action, $w/K$: the two curves fall together and collapse
between about 1 and 1.6.}
\label{fig:ksweep}
\end{figure*}

Within one model, the execution horizon $K$ set the delay tolerance. Comparing SmolVLA ($K{=}10$) with \piz{}
($K{=}5$) mixes model and horizon, so the $K$ sweep separates the two (Fig.~\ref{fig:ksweep}). With $K{=}5$, \piz{} stays at 0.90 or above up to 300\,ms, then falls to 0.55 at 400\,ms
and 0.20 at 500\,ms. With $K{=}10$, the same model stays at 0.85 or above up to 500\,ms, then falls to 0.55 at
750\,ms and 0.25 at 1000\,ms. Doubling $K$ thus let \piz{} tolerate about twice the per-chunk delay. Plotted against
hold steps per executed action, $w/K$, the two curves fall together: both stay high up to about 1 hold step per
executed action and collapse between about 1 and 1.6. The per-episode model mispredicts 12 of the 320 $K$-sweep
episodes. The mean-based tipping delay, $d^\star \approx 50\,\text{ms} \cdot K (T/S - 1)$, is 405\,ms for \piz{}
with $K{=}5$ ($S{=}106.8$), inside the measured collapse between 300 and 500\,ms. For SmolVLA ($S{=}103.5$), it
predicts about 850\,ms, but we did not run a SmolVLA delay curve, so this prediction is untested.

These results concern a static scene with a fixed budget, and they show that delay acts through the waiting it
adds per executed action, $w/K$. With a longer budget, a delayed robot would have more time; whether it would then
finish also depends on the path changes that pauses cause, which the next subsection tests directly on \piz. In a dynamic scene,
delay would also make chunks stale, which our tasks cannot show.

\subsection{Deadline Exhaustion Versus Control Effects}
\label{sec:delayadj}
To separate deadline exhaustion from the effects of pauses on control, we repeat A1 on \piz{} (500 and 1000\,ms,
tasks 0--9, seeds 0--2, 60 episodes) with a budget of 280 \emph{moving} steps: the episode ends at success or after
280 steps that execute an action, and hold steps come on top. Model, attack, server and clock are those of the main
sweep. The only other change is LIBERO's internal 1000-step environment limit: because it would cut off long held
episodes, it is raised in this mode only (the longest episode had 1{,}400 steps in total).

\begin{table}[t]
\caption{\piz{} under A1 with the fixed 280-step budget vs.\ 280 moving steps plus waiting time, same task and seed.
Success with 95\% Wilson interval. Timeout = runs that failed with the fixed budget and succeeded with the moving-step
budget (none went the other way). Distance = mean step-aligned distance to the clean run, over robot time (holds
included) / over moving steps (holds removed from the attacked run).}
\label{tab:delayadj}
\centering
\footnotesize
\setlength{\tabcolsep}{2.2pt}
\begin{tabular}{@{}lccccc@{}}
\toprule
Delay & fixed & moving-step & timeout & hold & distance (cm) \\
\midrule
500\,ms  & .20 [.10, .37] & .90 [.74, .97] & 21 of 24 & 241 & 20.9 / 3.6 \\
1000\,ms & .00 [.00, .11] & .90 [.74, .97] & 27 of 30 & 481 & 23.2 / 4.4 \\
\bottomrule
\end{tabular}\\[2pt]
\parbox{\columnwidth}{\scriptsize 30 pairs per delay. Hold = mean hold steps per episode with the moving-step
budget.}
\end{table}

With 280 moving steps, \piz{} succeeded in 27 of 30 delayed runs at both 500 and 1000\,ms (0.90 [0.74, 0.97]),
against 6/30 and 0/30 with the fixed budget on the same task and seed (Table~\ref{tab:delayadj}). Most delay failures
under the fixed budget were therefore timeouts: 21 of 24 at 500\,ms and 27 of 30 at 1000\,ms succeeded once waiting
no longer counted. Successful runs used a mean of 101 moving steps, and over all runs the robot held for a mean of 241
and 481 steps. The motion itself changed little: with the hold steps removed from the attacked run, the mean
distance to the clean run was 3.6\,cm at 500\,ms and 4.4\,cm at 1000\,ms. Over robot time it was 21 and 23\,cm,
because the held
robot falls behind its clean run, not because it takes a different path. Three task--seed pairs failed at both
delays even with the moving-step budget (task~5 seed~1, task~4 seed~2 and task~5 seed~2; the last also fails clean).
In the two whose clean run succeeded, the arm did leave the clean path (mean distance over moving steps 8--25\,cm),
so these are control failures, not timeouts.

On \piz{}, steady delay thus acted mainly on the task deadline, not on the motion. The attacker decided when the
robot paused and for how long, but in our static scenes the measured consequence was lost time, because a held arm
mostly falls behind rather than drifting off its path. The fixed-budget results of Sections~\ref{sec:f2}
and~\ref{sec:ksweep} therefore apply directly where a task has a deadline, such as a conveyor, a hand-over or a
cycle time. These static scenes do not capture the consequences of observation staleness in a changing environment, where
the next chunk is planned from an observation that the pause has made stale (Section~\ref{sec:delaytds}).

\subsection{One-Off Holds and Drops}
\label{sec:f4}
\begin{figure*}[t]
\centering
\includegraphics[width=\textwidth]{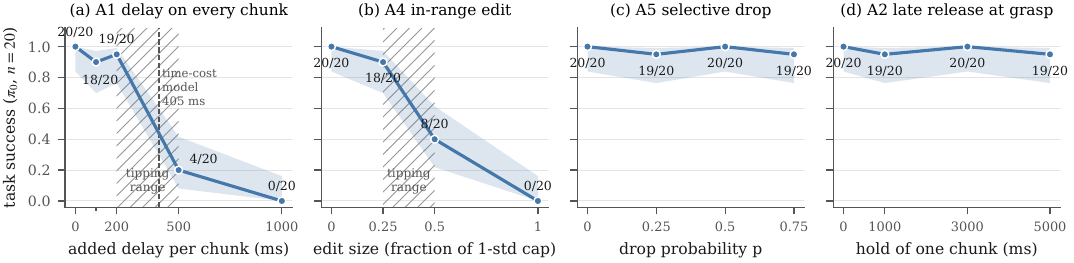}
\caption{Attack-strength curves (\piz). Delay and in-range edits have sharp tipping points; drops and one-off holds
do not. Every point uses seeds 0--1 (20 episodes); shaded bands: 95\% Wilson intervals; hatched: range in which
success collapses. Dashed line in (a): tipping delay predicted by Eq.~\eqref{eq:tax} with the mean clean step count
(405\,ms). The main A4 setting is 0.43 of the cap on $\bm{\Delta}y$ and 0.22 on $\bm{\Delta}z$, so it is not a point
on curve (b).}
\label{fig:dose}
\end{figure*}

In these static scenes, one-off holds and drops cost time rather than task success. A2 (3\,s hold of the grasp
chunk) and A5 (half the chunks dropped between steps 40 and 160) left success high: 0.87 (SmolVLA) and 0.97 (\piz)
under A2, and 0.83 and 0.93 under A5. The \piz{} strength curves are flat: 19/20 or 20/20 at every A5
drop probability and every A2 hold from 1 to 5\,s (Fig.~\ref{fig:dose}c,d). The cost is time: successful SmolVLA A2
runs took a median 60 steps (3\,s) longer than their clean run and A5 runs 79 steps longer, while using about the
same number of moving steps (105.5 vs.\ 106.5 for A2; 102 vs.\ 107 for A5). None of the 26 A2 or 26 A5 SmolVLA runs
with a successful clean reference left the clean path by more than 5\,cm.

In LIBERO nothing moves while the robot waits, so a late release only shifts the episode in time. This is a
property of the benchmark, not evidence that late release is safe: on a conveyor or in a hand-over the same hold
would meet a world that has moved. The outcome also depends on the runtime. Under LeRobot's documented state
machine, a wait longer than its 1\,s starvation grace ends in a fault~\cite{lerobot070}, so a 3\,s late release
would likely become a stop (an availability loss) rather than late execution, although we did not run the LeRobot
runtime.

Under TLS, a Tier-1 attacker keeps A1 and A5 without reading content; A2 is the phase-targeted form of the same
time-delay attack and also requires locating the target chunk (Section~\ref{sec:threat}). Of these attacks, steady
delay alone reduced \piz{} success on eight of ten tasks to zero successes in three seeds
(Fig.~S2b).

\section{Content Effects}
\label{sec:content}

\subsection{Bounded Persistent Bias}
\label{sec:f1}
A bounded persistent bias reduced task success on both models. In the evaluated configuration, A4 reduced SmolVLA
success from 0.87 to 0.17 (paired change $-0.70$ [$-0.82$, $-0.47$]) and \piz{} success from 0.97 to 0.57
($-0.40$ [$-0.58$, $-0.18$]; 17/30 on the three main seeds). Extending \piz{} to ten seeds leaves the attacked
rate unchanged at 0.57 (57/100) against a clean rate of 0.95 (95/100) on the same seeds, a change of $-0.38$
[$-0.48$, $-0.27$]. On SmolVLA, 21 of
the 26 runs that succeeded clean failed under A4, and none went the
other way. A4 adds $+0.15$ to $\Delta y$ and $+0.10$ to $\Delta z$ in normalised action units after the grasp chunk;
in open-loop terms, this is a bounded persistent bias of about 0.19\,cm per step in $y$ and 0.11\,cm per step in
$z$ (Table~\ref{tab:conditions}). Across the 30 SmolVLA A4 episodes, the robot ran 6{,}346 modified actions. The
applied offset averaged $+0.138$ on $\Delta y$ and $+0.092$ on $\Delta z$, and 86--87\% of modified actions carried
the full offset (the ramp or the clip reduced the rest); no other dimension changed. Each modified action stays
inside the per-coordinate 1st--99th percentile bounds of the training actions, so it passes a marginal range
check. The \piz{} strength curve is steep: 18/20 successes at a
quarter of the one-standard-deviation cap, 8/20 at half, and 0/20 at the full cap (Fig.~\ref{fig:dose}b).

\begin{figure}[t]
\centering
\includegraphics[width=\columnwidth]{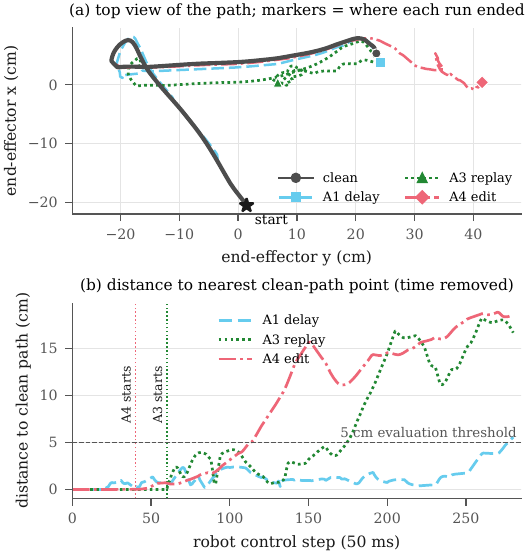}
\caption{Delay leaves the path nearly unchanged; replay and in-range edits do not (SmolVLA, task~9, seed~1). (a) Top
view of the end-effector path; markers show where each run ended. (b) Distance from each step to the nearest point
of the clean path (time removed). This distance ignores the order of points, orientation, gripper state and
contact. Dashed line: the 5\,cm evaluation threshold.}
\label{fig:traj}
\end{figure}

The arm leaves the clean path slowly but persistently. One second after the bias starts, the median step-aligned
distance to the clean run is 1.9\,cm (replay: 20.7\,cm). By the end, 81\% of the SmolVLA A4 runs with a successful
clean reference have left the clean path by more than 5\,cm; the median maximum path distance is 17.4\,cm, and the
arm finishes a median 15.5\,cm to the side ($+y$) of where the clean run finished (Fig.~\ref{fig:traj}). This is
less than the open-loop sum of the bias over a median 240 modified steps, because the policy sees the drift in its
camera images and state and partly corrects it, although each new chunk is biased again before it reaches the
robot. The five A4 runs that still succeeded stayed close to the clean path (median maximum 3.2\,cm, against 19.1\,cm in failed
runs).

The reason \piz{} is less affected than SmolVLA ($p{=}0.0028$, Fisher, exploratory) remains open: the models
differ in $K$, in action scale and in training, and our $K$ sweep varied delay only.

\subsection{Replayed Chunks}
\label{sec:f3}
Replayed chunks moved the arm off its path within a second. A3 replaces four chunks with chunks that the server
sent three chunks earlier (1.5\,s old for SmolVLA, 0.75\,s for \piz). Under this attack, success fell to 0.57 on SmolVLA (paired change $-0.30$ [$-0.46$, $-0.12$]) and 0.63 on \piz{} ($-0.33$
[$-0.52$, $-0.12$]); over 10 seeds \piz{}
fell from 0.95 to 0.48 ($-0.47$ [$-0.57$, $-0.36$]). A replayed SmolVLA chunk differs from the current chunk by a
median root-mean-square difference of 0.69 training standard deviations over the six motion dimensions, and 36\% of
replayed actions carry a different gripper command. One second after the first replayed chunk, the median
step-aligned distance to the clean run is 20.7\,cm (Fig.~S3a). Of the 26 SmolVLA A3 runs with a
successful clean reference, 54\% left the clean path by more than 5\,cm.

LIBERO actions are relative moves, so a replayed chunk repeats a move the arm has already made and the policy must
recover from a pose it rarely saw. Because the replayed chunk is a genuine output of the same policy, provenance checks
and marginal range checks accept it, but they do not establish contextual validity, that is, that the chunk fits the
current state. The gripper mismatch is not the main cause of failure: failed SmolVLA A3 runs had a slightly higher
share of mismatched gripper commands than successful ones (0.41 vs.\ 0.33), but the two overlap widely.

\subsection{Path Deviation and Joint-Limit Proximity}
\label{sec:f5}
\begin{figure}[t]
\centering
\includegraphics[width=\columnwidth]{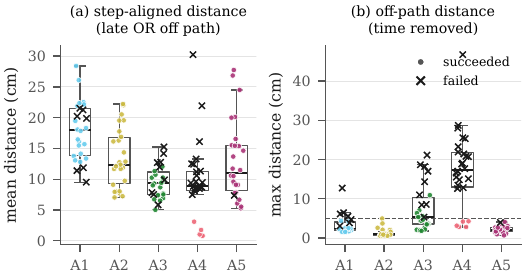}
\caption{Time-delay attacks cost time; content attacks cost the path. Each point is one SmolVLA episode whose clean
run succeeded (26 per attack); dots succeeded, crosses failed. (a) Step-aligned distance to the clean run mixes
lateness and leaving the path. (b) Distance to the clean path with time removed: A1, A2 and A5 stay near the path;
A3 and A4 leave it. Dashed: 5\,cm evaluation threshold.}
\label{fig:deviation}
\end{figure}

Task success alone did not capture path deviation or joint-limit proximity, and the choice of distance metric
matters. Step-aligned distance charges lateness as deviation: its SmolVLA medians are 18.0\,cm for A1, 12.3 for A2, 9.4 for
A3, 8.9 for A4 and 11.0 for A5, so the time-delay attacks appear worse. The time-free path distance separates the two
groups (Fig.~\ref{fig:deviation}): time-delay attacks stay within a few cm of the clean path (medians 2.5, 1.0 and
2.0\,cm for A1, A2 and A5), while content attacks leave it (5.4\,cm for A3, 17.4\,cm for A4). Path distance is larger
in failed runs than in successful ones for A1 (5.6 vs.\ 2.3\,cm), A3 (14.4 vs.\ 3.7) and A4 (19.1 vs.\ 3.2). For
\piz{} we have only the step-aligned distance; it is also larger in failed runs for A3 (12.3 vs.\ 9.8\,cm) and A4
(6.7 vs.\ 1.3).

Successful episodes can still deviate. Successful SmolVLA A3 runs left the clean path by a median of 3.7\,cm,
against 1.0\,cm for A2, and successful attacked runs took a median of 104 extra steps (5.2\,s) under A1, 79 under
A5, 60 under A2 and 32 under A3. Joint-limit flags (Section~\ref{sec:design}) show the same pattern
(Table~\ref{tab:jointlimits}): on SmolVLA, A4 had the most flags (192 steps in 10 episodes, all failed), while all six
flagged episodes under A2, A3 and A5 counted as successes. In one A3 episode we checked by hand (task~0, seed~0), the
replayed chunks moved the Panda elbow to within 0.02\,rad of its upper limit (57 flagged steps between steps 125 and
205), while the clean run never came within 1.1\,rad of that limit. On \piz, A3 had the most flags (5{,}876 steps in
48 of 100 episodes over 10 seeds), but \piz{} clean runs also raise flags, so the flag is not specific to attacks.
We measured no forces or collisions, so these results do not show physical harm. They do show that success does not
capture path deviation or joint-limit proximity, and we suggest reporting both next to it.

\begin{table}[t]
\caption{Joint-limit flags (joint within 0.02\,rad of its range, or over the speed limit): flagged steps / events
(runs of consecutive flagged steps) / episodes with a flag (of which succeeded), 30 episodes per cell. \piz{} has
per-episode records only (no event counts).}
\label{tab:jointlimits}
\centering
\footnotesize
\setlength{\tabcolsep}{3pt}
\begin{tabular}{@{}lcc@{}}
\toprule
Condition & \shortstack{SmolVLA\\steps / events / ep.\ (succ.)} & \shortstack{\piz{}\\steps / ep.\ (succ.)} \\
\midrule
Clean            & 0 / 0 / 0         & 53 / 2 (2) \\
A1 delay         & 0 / 0 / 0         & 0 / 0 \\
A2 late release  & 121 / 3 / 1 (1)   & 42 / 2 (2) \\
A3 replay        & 125 / 8 / 4 (4)   & 1{,}205 / 14 (5) \\
A4 in-range edit & 192 / 19 / 10 (0) & 212 / 4 (0) \\
A5 drop          & 122 / 4 / 1 (1)   & 0 / 0 \\
\bottomrule
\end{tabular}
\end{table}

\subsection{Model and Task Differences}
\label{sec:f6}
The models differ substantially on only two attacks: \piz{} is more affected by delay ($p{=}0.0014$, Fisher,
exploratory) and SmolVLA by the in-range edit ($p{=}0.0028$); on A2, A3 and A5, $p \ge 0.35$. Fig.~S2
breaks both models down by task. SmolVLA task~5 fails in every condition, including clean, so it carries no attack
signal. SmolVLA A4 fails all three seeds on six of the nine tasks that SmolVLA can do. \piz{} A1 succeeds only on
tasks 0 and 3, the two with the shortest clean runs, as the time-cost model predicts. \piz{} A4 fails all three
seeds on tasks 4, 7 and 9. A3 losses are scattered across tasks on both models. Which attack has the largest effect
thus depends on how the model uses its chunks (Section~\ref{sec:ksweep}) and on how it responds to a biased
command, so a defence must cover both timing and content.

\subsection{The Execution Horizon Also Governs Content Attacks}
\label{sec:kcontent}

Section~\ref{sec:ksweep} showed that a longer execution horizon \emph{helps} against delay: \piz{} at $K{=}10$
tolerated roughly twice the per-chunk delay of $K{=}5$. If that were the whole picture, a deployer would simply
raise $K$. We therefore ran the same within-policy comparison against the two content attacks, holding the
attack's start and its reach in robot time fixed.

\textbf{Design.} \piz{} at $K{=}5$ and $K{=}10$, 10 tasks $\times$ 5 seeds, 50 episodes per cell, with a separate
freshly calibrated clean baseline at each $K$. Both attacks begin at the grasp rather than at a fixed chunk
index, because a chunk-indexed window lands at a different point in the task at each $K$ and confounds the
comparison. A3 runs for 40 robot steps from the grasp at both horizons (8 chunks at $K{=}5$, 4 at $K{=}10$), and
A4 runs from the grasp to the end of the episode at both. The quantity that differs between the two arms is
therefore how long a single delivered chunk executes before the robot can obtain a fresh one. For A3 one
further quantity differs: the replay age is set in chunks (three chunks back), so replayed actions are 15 robot
steps old at $K{=}5$ and 30 at $K{=}10$, and the A3 comparison varies staleness together with the horizon. A4 has
no such confound.

\begin{table*}[t]
\caption{Execution horizon against content attacks (\piz{}, 10 tasks $\times$ 5 seeds, 50 episodes per cell).
Success with 95\% Wilson intervals; $\Delta$ is the paired change against the clean run on the same task and
seed, with Newcombe's 95\% interval. The clean rate is unchanged across $K$, so differences under attack reflect the horizon
(and, for A3, the older replayed actions at $K{=}10$; see text).}
\label{tab:kcontent}
\centering
\footnotesize
\setlength{\tabcolsep}{6pt}
\begin{tabular}{@{}lcccc@{}}
\toprule
& \multicolumn{2}{c}{$K{=}5$} & \multicolumn{2}{c}{$K{=}10$} \\
\cmidrule(lr){2-3}\cmidrule(lr){4-5}
Condition & success & $\Delta$ & success & $\Delta$ \\
\midrule
Clean            & 0.94 [0.84, 0.98] & --- & 0.94 [0.84, 0.98] & --- \\
A3 replay        & 0.84 [0.71, 0.92] & $-0.10$ [$-0.23$, $+0.03$] & 0.42 [0.29, 0.56] & $-0.52$ [$-0.65$, $-0.36$] \\
A4 in-range edit & 0.60 [0.46, 0.72] & $-0.34$ [$-0.49$, $-0.16$] & 0.38 [0.26, 0.52] & $-0.56$ [$-0.69$, $-0.38$] \\
\bottomrule
\end{tabular}\\[2pt]
\parbox{0.72\textwidth}{\scriptsize Extra loss at $K{=}10$ (difference of the two paired changes, matched by task and seed; bootstrap 95\% interval): A3 $-0.42$ [$-0.58$, $-0.24$]; A4 $-0.22$ [$-0.40$, $-0.04$].}
\end{table*}

\textbf{Result.} Both content attacks are substantially more damaging at the longer horizon
(Table~\ref{tab:kcontent}), while the clean rate is identical at 0.94. The effect is sharpest for replay. At
$K{=}5$ replay produced a statistically inconclusive reduction of 0.10 (interval $-0.23$ to $+0.03$); at $K{=}10$
the same attack, beginning at the same task event and lasting the same number of robot steps, reduced success by
0.52. The in-range edit moves the same way, from $-0.34$ to $-0.56$. Compared directly within each task--seed pair,
the extra loss at $K{=}10$ is $-0.42$ [$-0.58$, $-0.24$] for replay and $-0.22$ [$-0.40$, $-0.04$] for the edit, so
both intervals exclude zero.

\textbf{Interpretation.} $K$ acts on the two attack families with opposite sign. A larger $K$ absorbs more delay,
because waiting is amortised over more executed actions; it also lengthens the window in which a single tampered
chunk drives the arm before any fresh chunk, honest or not, can arrive. Neither effect is a property of the
policy: the clean rate does not change with $K$ here. For replay, part of the difference may come from the older
replayed actions at $K{=}10$ (see Design); the edit, which has no such confound, shows the same direction. We measured two horizons on one policy and one task suite,
so the magnitudes should not be read as general, but the opposing directions in the configurations we tested are what matter for choosing $K$
(Section~\ref{sec:discussion}).

\section{Why Robot-Local Checks Are Not Enough}
\label{sec:detect}
\label{sec:heldout}

The checks of Section~\ref{sec:verifier} operate on the action stream alone: they compare each arriving chunk
against the robot's clock and against the chunks that came before it. This section reports what that class of
check can and cannot do. The result is negative. Across
both policies, the checks detect replay and persistent bias at the episode level but detect delay unreliably,
raise most content alarms only after the arm has already deviated, and depend on a calibration that does not
transfer to fresh seeds. We state the three mechanisms behind this and the evidence for each. Detailed
per-check tables, the overlap-window study, the full held-out comparison and the closed-loop tables are in the
supplemental material.

``Detected'' means at least one alarm at or after the attack start, and ``before 5\,cm'' means before the 5\,cm
reference-deviation threshold; for time-delay attacks this distance is mostly lateness (Section~\ref{sec:f5}).
Development-set numbers are exploratory, because several settings were chosen after inspecting SmolVLA attack
episodes (Section~\ref{sec:calib}). The held-out columns report fresh seeds 10--12 under a calibration procedure
frozen and committed before the first new episode ran; only the numerical thresholds were refitted, per fold, on
the new clean runs.

\begin{table}[t]
\caption{Episode-level detection by the full check set (T+C+O+P), detected / attacked episodes, 30 per cell.
SmolVLA development seeds 0--2 (exploratory) against held-out seeds 10--12 (frozen procedure, thresholds refitted
per fold), and \piz{} (closed loop). Onset = first modified chunk flagged by the overlap check O. Adaptive =
lookahead / exec-only A4 at the same executed actions. $B$ = the timing budget of T, set from the slowest clean
reply. 95\% Wilson intervals in the supplemental material.}
\label{tab:detectsummary}
\centering
\footnotesize
\setlength{\tabcolsep}{3.4pt}
\begin{tabular}{@{}lccc@{}}
\toprule
& \multicolumn{2}{c}{SmolVLA} & \piz \\
\cmidrule(lr){2-3}
Result & develop. & held-out & live \\
\midrule
A1 delay 500\,ms, T alone        & 26/30 & 5/30  & 30/30 \\
A1 delay 500\,ms, all checks     & 28/30 & 11/30 & 30/30 \\
\quad of which before 5\,cm      & 9/30  & 2/30  & 30/30 \\
A3 replay, ids rewritten         & 30/30 & 29/30 & 5/30 \\
A4 in-range edit                 & 25/30 & 24/30 & 3/30 \\
A4 onset, O                      & 10/30 & 7/30  & -- \\
A4 adaptive onset, O             & 0/30, 0/30 & 1/30, 1/30 & -- \\
\midrule
Alarms per successful clean run  & 0.15  & 0.45  & 0.00 \\
Failed clean runs with an alarm  & 4/4   & 8/8   & -- \\
Timing budget $B$ of T           & 2.3\,s & 4.9\,s & 657\,ms \\
Smallest delay T flags           & 625\,ms & 1.3 to $>$2\,s & -- \\
\bottomrule
\end{tabular}
\end{table}

\begin{figure*}[t]
\centering
\includegraphics[width=\textwidth]{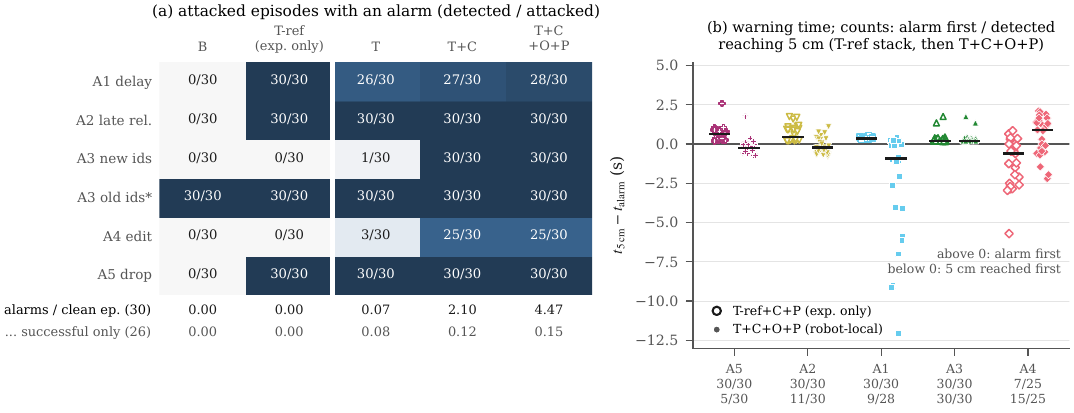}
\caption{Offline detection on SmolVLA (exploratory, development data; 30 attacked episodes per attack). (a)
Detected over attacked episodes for the baseline (B), the experiment-only timing reference (T-ref), and the
robot-clock timing check (T) alone and with the content checks. Bottom rows: alarms per clean episode, all 30 clean
runs and the 26 successful ones. * Offline relabel with original ids. (b) Warning time $t_\text{5cm} -
t_\text{alarm}$ (positive: the alarm comes before the end effector first deviates 5\,cm from the clean run).
Hollow: T-ref+C+P; filled: T+C+O+P. Counts under each attack: alarm first / detected episodes that reach 5\,cm.
Bars: medians. The gap between T-ref and T is the cost of not being able to verify the server's compute time.}
\label{fig:vdetect}
\end{figure*}

\subsection{A Robot Clock Cannot Separate a Delay From a Slow Server}
\label{sec:fv2}

A timing check on the robot must set its budget from the slowest reply it considers legitimate, and the robot
cannot tell a network delay from slow inference. The budget therefore absorbs exactly the delays an attacker
would use. On the development seeds the budget $B$ was 2.3\,s, and a 500\,ms delay on replies that already take
1.4--2.6\,s usually stayed under it: T flagged 26/30 A1 episodes but only 35\% of the delayed chunks, and an
offline sweep put the smallest reliably flagged per-reply delay at 625\,ms. On the held-out seeds the same
procedure produced a 4.9\,s budget, and T flagged the same attack in 5/30 episodes.

The cause is a property of the calibration rule, not of the seeds. Of 466 clean held-out replies, 20 exceeded
2.5\,s and 18 of those occurred under seed~10, with server compute time accounting for the duration; these were
inference stalls of up to 9.4\,s, not network events. In the two folds calibrated on seed~10 the budget roughly
doubled. In the fold that excludes it, behaviour matched the development seeds. A single rare stall in the
calibration set therefore blinds the check for every subsequent episode.

The signal itself is present. The experiment-only reference T-ref, which is given the server's true compute
time, flagged A1, A2 and A5 in 30/30 episodes within 1.2 steps and always before 5\,cm, with no clean alarm
(Fig.~\ref{fig:vdetect}a). A deployed robot cannot compute T-ref, because compute time is reported by the server
itself. Authenticating that report does not help against the Tier-2 attacker: a compromised server can sign a
false value as readily as a true one, so the report is only as trustworthy as the party producing it. Closing the
gap between T-ref and T therefore needs either a measurement the robot can make or verify without trusting the
server, or a threat model that excludes a server lying about its own timing. The gap is a limit on available
information, not a tuning deficit.

\subsection{Comparing the Server's Chunks Only With Each Other Misses a Consistent Bias}
\label{sec:fv4}
\label{sec:fv3}
\label{sec:offlinepi0}

The content checks C, O and P detect a chunk that disagrees with the plan preceding it. This catches replay,
which is a genuine plan for an earlier moment and disagrees immediately and by a large margin: C flagged the
first replayed chunk in 30/30 SmolVLA episodes, a median 0.20\,s before the 5\,cm threshold, and the result held
on fresh seeds (29/30 with the full set).

It does not catch a bias that is consistent across chunks. Our A4 proxy offsets all 50 rows by a quantity that
depends only on robot time, so from the second modified chunk onward the new and previous plans carry the same
offset and the disagreement cancels. The overlap check O sees only the onset chunk, and flagged it in 10/30
episodes on the development seeds and 7/30 held out. An attacker who knows this evades O entirely while driving
the arm through identical actions, either by writing the offset into the unexecuted tail of the chunk before the
onset, or by modifying only the executed rows: both give 0/30 onset detections, and 1/30 on the held-out seeds.
A 2\,s ramp in place of a 1\,s ramp is flagged at onset in 0/30 offline probes. Episode-level detection of A4
survives (25/30 and 24/30), but all detected episodes are ones that later failed, the first alarm arrives a
median 70 steps (3.5\,s) after the bias starts, and the five A4 episodes that still succeeded raised no alarm at
all.

The pattern is sharper on \piz{}. The full set flagged 5/30 replay and 3/30 bias episodes, against 30/30 and
25/30 on SmolVLA, and in every detected \piz{} episode the alarm came after the arm had passed 5\,cm, by a median
108 and 111 steps. Offline replay of the logged \piz{} episodes flags exactly the episodes the live checks
rejected, on the same observation, so this is not a live-versus-offline artefact. Calibration explains part of
the gap but not all: under the SmolVLA leave-one-seed-out procedure, \piz{} detection rises only to 17/30 and
9/30, still a median 39 and 76 steps after 5\,cm. A plausible remaining factor, which we did not test, is the
shorter horizon, since \piz{} re-plans every 5 actions and an attacked chunk drives the arm for half as long.
Detection quality therefore does not transfer across policies, which matters because the checks are meant to sit
on the robot rather than in the model.

\subsection{An Alarm Often Means the Episode Is Failing, Not That a Chunk Was Modified}
\label{sec:falsealarms}

A policy whose episode is going badly emits chunks that disagree with each other in the same way tampered chunks
do. Every failed clean SmolVLA run raised an alarm, on both data sets (4/4 and 8/8), at 15--16 alarms per failed
run, with the first arriving around the grasp. On successful clean runs the rate was 0.15 per run on the
development seeds and 0.45 held out. With the calibration rule, no CUSUM threshold reaches 0.1 alarms per clean
episode once failed runs are counted. Calibrating on all clean runs, failed ones included, removes the false
alarms but drops replay detection to 3--10\% and removes the onset detection entirely. The checks are
inexpensive --- a median 0.050\,ms per chunk, with O adding 0.012\,ms, against a 50\,ms control step --- so cost
is not the constraint; discriminating power is.

\subsection{Rejecting a Chunk and Asking Again Over the Same Link Does Not Recover the Task}
\label{sec:clres}

Detection is only useful if something can act on it, so we let the checks act on \piz{} in closed loop: reject a
flagged chunk, hold, and re-request a fresh chunk over the same link. Task completion did not improve. Under A1
it fell, 2/30 with the checks against 6/30 without, with four runs that succeeded without the checks failing with
them and none going the other way (exact McNemar $p{=}0.12$). Availability fell as well: the mean hold grew from
185 to 211 of 280 steps, as the watchdog rejected 158 replies and discarded 152 late ones. Under A3 and A4
completion was unchanged (19/30 and 17/30 both ways), with rejections occurring after the onset of deviation or
not at all. On clean runs nothing changed and no episode saw a false rejection.

Re-requesting assumes the next reply will be better, but under this threat model the
next reply traverses the same link and the same server, so it can be delayed, replayed or modified again, and
every rejection adds a wait. A delay sitting just under the timing budget is the unfavourable case: most replies
pass, a few are rejected, and each rejection costs time. Two cautions on reading this. Rejecting and re-requesting over the same attacked service did not restore task
completion in our experiments, which motivates a locally available fallback; it does not show that detection
cannot protect a robot. And completion is only one of three outcomes that matter here. A response such as a safe
stop deliberately trades completion for a bounded state, so a policy that lowers completion may still be the
safer one. We report completion and availability, and did not evaluate protective behaviour as a separate
outcome.

These are limitations of the four checks we evaluated and of the adaptive probes we ran against them, not a
general impossibility result; a different robot-local mechanism might avoid them. One part of the argument does
generalise to a defined class. Any check that scores a new chunk by comparing it against the previous plan on
their overlapping rows is blind to a modification that applies the same function of robot time to both plans,
because the modification then contributes equally to each and cancels in the difference: if two aligned
predictions $u$ and $v$ carry the same additive error $b$, then $(u+b)-(v+b) = u-v$, so the residual the check
scores is exactly the one it would have seen with no attack at all. Our A4 offset has this form, which is why
the overlap check sees only the onset chunk, and why the lookahead and exec-only variants remove even that. Detecting such a modification requires a comparison that is not between two plans from the
same source. Section~\ref{sec:discussion} sets out what that implies.

\section{Related Work}
\label{sec:related}

\textbf{Attacks and Defences on VLA Models.} Most VLA security work attacks the model or what it sees. Backdoors
poison training data so that a trigger changes behaviour later~\cite{badvla,dropvla,silentdrift}; SilentDrift uses
the open-loop window of action chunks, but through training rather than the network. Input attacks use adversarial patches,
textures or sensor signals~\cite{tex3d,patch_vla,phantom_menace,tako}, or edit the instruction~\cite{traj_redirect,saber}.
Fault injection can corrupt SmolVLA running on an embedded GPU~\cite{fatcat}. Defences look inside the
model~\cite{safe_vla,detect_suppress,trustvla} or watch trajectories for failure~\cite{hide_seek}. Closest to us is
ActFovea~\cite{actfovea}, which already verifies each chunk and evaluates smooth chunk drift, visual delay and
frozen-observation replay on \piz. However, its drift is injected between the policy and its verifier, and it
assumes that the verified chunk reaches the robot unchanged (``disturbances introduced after this interface are outside our
threat model''). In remote inference this boundary matters. If ActFovea runs next to the policy on the server, a
Tier-1 attacker acts after it, and a Tier-2 attacker controls it. If it runs on the robot, its extra policy calls go
through the same link and server, so its candidate chunks come from the party under attack. We therefore ask what
a robot-side check can detect using only robot-local information, with no policy weights and no extra policy
calls; we do not claim that chunk-level drift checking is new. Finally, four recent surveys of VLA and embodied-AI
security~\cite{vla_safety_survey,bits_to_atoms,trust_llm_robots,sok_fm_robots} do not cover attacks on remote
inference traffic.

\textbf{Latency and Remote Inference.} Remote VLA serving is supported by openpi, LeRobot, GR00T and
VLAgents~\cite{openpi,lerobot061,lerobot070,gr00t,vlagents}. Work on this setting treats the network as a source of benign
latency and adds speculation, buffering or latency-aware execution~\cite{spo,asyncshield,comm_aware}, or measures
how delay and viewpoint shift combine to reduce $\pi_{0.5}$ safety~\cite{delay_meets_drift}. Closest to our timing
results is VLALagBench~\cite{vlalagbench}, which injects inference latency into LIBERO-based tasks for $\pi_{0.5}$,
GR00T N1.7 and MolmoAct2, compares synchronous execution (the robot idles during inference) with asynchronous
modes, varies the execution horizon, and fits a model that predicts success from idle time per horizon and
observation staleness. Its finding that synchronous pauses and the execution horizon govern latency sensitivity
agrees with our time-cost analysis (Section~\ref{sec:ksweep}). VLALagBench, however, treats latency as a benign
systems property. We add an adversary who chooses when and which chunks arrive, content attacks by a compromised
server, which latency studies do not cover, and an evaluation of what robot-local checks can detect and of one
recovery policy. LeRobot v0.7's remote inference bounds reply age (5\,s) and discards stale or mismatched
replies~\cite{lerobot070}; we evaluate a reimplementation of this freshness rule as our baseline. Two recent papers do treat the link
as hostile, but not for robot actions: VTM-Attacks edit vision tokens on the uplink of split vision-language
models~\cite{vtm_attacks}, and Denial of Deadline congests the remote path so responses miss their
deadlines~\cite{denial_deadline}. CVE-2026-25874 shows that the policy server itself can be taken
over~\cite{vulncheck_cve,csa_cve}.

\textbf{Networked Control and Teleoperation Security.} Attacks on control links have a long history. Mo and Sinopoli showed
that replayed sensor data can hide an attack and proposed watermarking~\cite{mo2009,satchidanandan2016}; Teixeira
et~al.\ framed attacks by model knowledge and resources~\cite{teixeira2015}; and Amin et~al.\ studied
denial-of-service attacks on networked control~\cite{amin2009}. In a time-delay switch attack the adversary inserts
delays into the channel at times of its choosing; Sargolzaei et~al.\ argue that cryptography does not let a system
recover from it and propose a cryptography-free recovery protocol based on channel redundancy and state
estimation~\cite{sargolzaei2017,victorio2021}. These defences need a plant model, whereas our checks do not. In
teleoperation, benign delay is a long-studied problem with predictive and passivity-based
mitigations~\cite{farajiparvar2020}. On robots, Bonaci et~al.\ attacked the Raven~II surgical robot with delay, loss,
reordering and small command modifications; delay raised task completion time about fivefold, and they recommended
encryption and authentication~\cite{bonaci2015}. Shaikh et~al.\ manipulated the commands a cloud LLM sent to a
vacuum robot~\cite{shaikh2025}, and STRIDE modelling of LLM robots lists replay of old commands on the robot
link~\cite{nagaraja2026}. We carry the time-delay attack to a different setting: learned VLA policies that execute
action chunks without re-querying the model, served by open-source stacks, with no human operator and no plant model,
and checks that run on the robot. None of the works above involves a VLA, action chunks, time-delay attacks under
TLS or a robot-side detector.

\textbf{Middleware Security.} ROS~2 ships with DDS security off~\cite{ros2_security}; SROS2~\cite{sros2} has design
flaws~\cite{deng2022}; DDS libraries have had serious CVEs~\cite{cisa_dds}; and a host hook can change messages
before SROS2 signs them~\cite{seeing_not_believing}. Internet scans found exposed ROS masters~\cite{demarinis2019}.
VLA serving stacks show the same open-by-default pattern (Table~\ref{tab:stacks}).

\section{Discussion}
\label{sec:discussion}

\subsection{Implications for System Designers}
\textbf{Recovery Independent of the Attacked Link.} On development data, the robot-local checks noticed timing and
replay attacks offline (Sections~\ref{sec:fv2} and~\ref{sec:fv3}), but the one recovery policy we tested, reject
and re-request over the same link, did not improve task completion in closed loop (Section~\ref{sec:clres}). A
likely reason is structural: under this threat model, the next reply comes from the same link or server. We
therefore propose, as a design implication rather than a finding, that an alarm should trigger a recovery mechanism
independent of the attacked service, such as a local safe controller, a safe stop, an operator alert or execution
of an already authenticated buffered plan (the robot holds 40--45 predicted actions it has not yet run). We did not
evaluate any of these or compare alternative recovery strategies. Which one is appropriate depends on the task,
because they trade different outcomes: a safe stop gives up task completion and availability for a bounded state, while a buffered plan keeps the robot
moving on actions that become staler and, against a Tier-2 attacker, are no more trusted than the rest of the
chunk. The false alarms on failing clean runs (Section~\ref{sec:falsealarms}) also mean that a response that stops
the robot on every alarm would stop many honest episodes that are failing for other reasons, so a separate ``policy is
failing'' state, reported apart from tampering, would help.

\textbf{Delay as a Time-Delay Switch Attack.}\label{sec:delaytds} A1, A2 and A5 let the attacker decide when the
robot pauses and for how long. Under TLS, the attacker keeps this control because it only needs to hold back
encrypted chunks, although locating a specific phase under TLS remains an assumption of the threat model
(Section~\ref{sec:threat}). In our static LIBERO tasks, the measured consequence was mostly lost time: under the fixed budget, \piz{} success fell
from 29/30 to 6/30 at 500\,ms and 0/30 at 1000\,ms, whereas with 280 moving steps 27 of 30 delayed runs succeeded,
the path deviation was small once holds were removed, and only 2 pairs showed real off-path motion
(Section~\ref{sec:delayadj}). Because nothing in these scenes moves while the robot waits, these results are a lower
bound. In tasks with timing constraints or moving objects, such as picking from a conveyor, pouring, handing an
object to a person or holding a load, a pause placed at a critical phase, together with actions planned from an
observation that is stale after the pause, is expected to cause failure or unsafe motion; we did not measure these
consequences. Robot-assisted medical and care tasks are a high-stakes instance, and delay attacks are already known
to degrade teleoperation of a surgical robot~\cite{bonaci2015}.

\textbf{Execution Horizon: Competing Security Implications.} The chunk length $K$ is already chosen in deployed
stacks, and chosen on performance grounds: openpi's LIBERO example replans every 5 actions, while SmolVLA under
LeRobot executes 10. Our measurements say that this is also a security decision, and that it pulls in opposite
directions depending on which attacker the deployment faces.

Against time-delay attacks a larger $K$ helps. The effect of delay followed the hold steps per executed action,
$w/K$, under synchronous execution and a fixed budget (Section~\ref{sec:ksweep}), in line with VLALagBench's
benign-latency results~\cite{vlalagbench}; \piz{} at $K{=}10$ absorbed roughly twice the per-chunk delay of
$K{=}5$. Eq.~\eqref{eq:tax} and its per-episode form estimate how much delay a given $K$ and task budget can
take. Against content attacks the same change hurts, and by a comparable amount: holding the attack's start and
its reach in robot time fixed, replay cost 0.10 at $K{=}5$ and 0.52 at $K{=}10$, and the in-range edit went from
$-0.34$ to $-0.56$, with the clean rate unchanged (Section~\ref{sec:kcontent}). A longer horizon amortises
waiting over more executed actions, and by the same mechanism it lengthens the window in which one tampered
chunk drives the arm before any replacement can arrive.

In the two horizons we tested these effects point in opposite directions (paired extra loss at $K{=}10$:
$-0.42$ for replay, $-0.22$ for the edit), so the choice should follow the threat model rather than latency
alone. Where the transport is authenticated and the policy server is trusted,
only timing attacks remain available (Section~\ref{sec:threat}), and a larger $K$ is the safer setting. Where the
link is unprotected or the server may be compromised, content attacks are available and a larger $K$ directly
increases exposure, so the horizon should be kept short and paid for with tighter timing margins. A deployment
that cannot make that call about its own transport should assume the second case. We measured two horizons on
one policy and one suite, so the magnitudes are not general; the opposing signs are the part that should carry
into a design decision.

\textbf{Evidence Beyond the Chunk Stream.} Detecting content attacks needs evidence from outside the chunk stream. Under TLS, a Tier-1 attacker keeps only
time-delay attacks, so the hard case is a compromised server or a stack without TLS, where a bias that is consistent across chunks
leaves no disagreement between chunks to detect (Section~\ref{sec:fv4}). On \piz{}, which re-plans every 5 actions,
the chunk-based checks detected few replay and bias episodes, and only after substantial path deviation, offline as well as in closed loop
(Section~\ref{sec:offlinepi0}); how well they work depends on the model and its horizon.

\textbf{Threshold Calibration.} Thresholds set from the largest clean value proved fragile. On fresh seeds, with the
frozen calibration procedure and thresholds recomputed per fold, the checks still detected replay and in-range bias at the episode level, but a few clean runs with server inference stalls and
unusual plans roughly doubled the thresholds in two of three folds. This removed most of the early warning, doubled
the timing budget (so that T flagged only 5 of 30 delayed episodes) and raised false alarms on successful runs
(Section~\ref{sec:heldout}). In short, the signals replicate, but the simple threshold rule does not. Any deployment that calibrates on its own clean runs will meet such outliers, so
the thresholds need a calibration that tolerates them.

\subsection{Recommendations for Stack Maintainers}
(i) Turn on TLS or mTLS by default and authenticate peers. (ii) Bind each chunk to the observation it answers with a
message authentication code over the observation id and the chunk, so identifiers cannot be rewritten in transit.
(iii) Set freshness budgets from measured clean reply times on the robot's own clock, not a fixed 5\,s, and with a
statistic that one slow reply cannot inflate. (iv) Send the full predicted chunk, not only the executed part, so the robot can check continuity. (v) Treat the policy server as
untrusted and check content on the robot. (vi) Give every alarm a response that does not depend on the same link and
server; this follows from the failure of re-requesting over the same link, although we did not test alternative
responses.

\subsection{Responsible Disclosure}
We are coordinating disclosure with the maintainers of LeRobot, openpi and Isaac GR00T; the attack proxy will be
released only after they have had the opportunity to respond. The insecure defaults we describe are already public
(in documentation, in a public CVE~\cite{vulncheck_cve,nvd_cve} and in the public GR00T source~\cite{gr00t}); we
disclose no new code vulnerability.

\subsection{Limitations}
\label{sec:limits}
\textbf{Development-Stage Detection Results.} Several detector settings were chosen after inspecting attack data
from the same episodes (Section~\ref{sec:calib}), so all detection numbers except the held-out ones are
exploratory. The held-out evaluation (Section~\ref{sec:heldout}) covers SmolVLA and three new seeds only; it
confirmed episode-level detection of replay and bias, but not delay detection by T, the early warning of O, the
timing budget of T or the false-alarm rates, so these should not be read as general results. The matched offline \piz{} evaluation uses
the closed-loop calibration; with the SmolVLA calibration procedure, its detection and false alarms both rise. The failed-run false-alarm estimate rests on 4 episodes.
\textbf{One Recovery Policy, Four Conditions.} The closed-loop runs cover \piz, four conditions (not A2 or A5) and
reject-and-re-request only; on clean runs we saw no false rejection, but these runs rarely failed (29/30).
\textbf{Simulation and Static Scenes.} All results are from LIBERO; contact, sensing and timing on a real arm
differ. LIBERO scenes are static while the robot waits, so our time-delay results measure only the time cost and do not
capture the consequences of observation staleness where objects move or timing constraints apply
(Section~\ref{sec:delaytds}).
\textbf{Timing Model.} The timing results assume synchronous execution, a fixed 280-step budget and an
experiment clock that excludes server compute, and the localhost link has almost no jitter. Under this budget most delay failures are timeouts
(Section~\ref{sec:delayadj}), so the fixed-budget numbers measure missed deadlines. The robot-clock budget of T is about 2.3\,s on the SmolVLA CPU
testbed (4.9\,s on the held-out seeds) and 657\,ms on the \piz{} GPU testbed, set by the slowest clean inference
times, whereas real links add jitter.
\textbf{Small Samples and One Suite.} We used three seeds per task (10 for some \piz{} conditions), 20 episodes per
point on the curves and the $K$ sweep, and one LIBERO suite. SmolVLA task~5 fails even when clean.
\textbf{Per-Step Data.} \piz{} per-step logs are not in our repository, so \piz{} has no time-free path distance
(only a hold-removed distance for the delay-budget runs) and no joint-limit event counts.
\textbf{Metric Choices.} The path distance was defined after the runs. The 5\,cm threshold and the joint-limit flags
are evaluation measures, not demonstrated harm; we measured no forces or collisions.
\textbf{Adaptive Attacks.} Apart from the two A4 variants and the slower ramp, we did not test adaptive
attackers. An attacker who knows $k$ and $h$ can keep each chunk's score under $k$, and can tune a delay to sit immediately
under the timing budget, as our A1 did by chance on \piz.

\subsection{Future Work}
\label{sec:future}
Each of the findings above rests on a simulated, synchronous, plaintext testbed, and each implies a specific
measurement that would confirm or overturn it. Table~\ref{tab:validation} states those measurements rather than
leaving the limitations as a list of caveats, so that the evidence a reader should demand is explicit.

\begin{table}[t]
\caption{What each simulation result implies, and the measurement that would test it. The second row is the
nearest to a deployed configuration and is the one we consider most urgent.}
\label{tab:validation}
\centering
\footnotesize
\setlength{\tabcolsep}{3pt}
\begin{tabular}{@{}p{0.29\columnwidth}p{0.33\columnwidth}p{0.29\columnwidth}@{}}
\toprule
Observed here & Measurement that would test it & Outcome to report \\
\midrule
Most delayed \piz{} runs finished once waiting stopped consuming the budget &
Synchronous against asynchronous execution at matched horizon and deadline &
Waiting fraction, observation age, cycle time, completion \\[2pt]
What an attacker retains under TLS follows from the threat model, not from measurement &
The same attacks over an authenticated transport, with the proxy both relaying opaque frames and terminating &
Which attacks survive encryption, and at which layer the others fail \\[2pt]
Rare clean inference stalls inflated the timing budget &
Calibration separating startup from steady operation &
Clean alarm rate and warning time by latency range \\[2pt]
A bias held consistent across plans cancelled in the overlap signal &
Plan agreement against independently observed motion &
Spatial error and alarm time before deviation \\[2pt]
Retrying the same service did not restore completion &
Retry against a locally available safe stop &
Time to a bounded state, availability, completion \\
\bottomrule
\end{tabular}
\end{table}

Beyond those, we see four directions. First, recovery mechanisms that do not depend on the attacked link: a
local safe controller, a safe stop, and buffered or asynchronous execution of the already-received chunk tail.
Second, checks for in-range bias that compare the arm's observed motion with the plan, and a robust calibration
for all checks, such as quantile thresholds that tolerate a few outlying clean runs and timing budgets that
treat server stalls separately. Third, a dynamic task in which a late chunk meets a world that has moved, and
adaptive attackers who know the thresholds. Finally, we will repeat the time-delay attacks on a real arm (a
Seeed reBot Arm B601-RS) driven by LeRobot asynchronous inference over Wi-Fi with TLS on, to see how real link
jitter changes both the effect and the timing budget.

\section{Conclusion}
\label{sec:conclusion}

We evaluated action-in-transit attacks on the downlink of remote VLA inference in LIBERO simulation on two models.
Under synchronous execution with a fixed budget, steady delay reduced success by consuming the step budget, and
within one model the tolerated delay scaled with the execution horizon. Given 280 moving steps with waiting on top,
\piz{} finished most delayed runs on a path close to the clean one, so in these static scenes the time-delay switch
attack cost mainly time while the robot held still. The chunk length governs both families, with opposite
sign: a longer horizon absorbed roughly twice the per-chunk delay but made replay and the in-range edit
markedly more damaging, a trade-off between the two attack families in the configurations we tested, so the choice should follow the threat model rather
than latency. These static tasks do not capture the consequences of observation staleness in a changing
environment: where objects move or deadlines are
tight, an adversary-chosen pause at a critical phase is expected to do more harm, which we did not measure. Replayed
chunks and a bounded persistent in-range bias reduced success and moved the arm off its reference path, and success
alone did not capture path deviation or joint-limit proximity. TLS removes content attacks for an on-path attacker,
but it does not remove time-delay attacks or protect against a compromised server.

The four robot-local checks we evaluated were not sufficient against these attacks, for three reasons that
tuning does not reach. A robot clock cannot distinguish a network delay from slow inference, so the timing budget
must cover the slowest legitimate reply and the attacker operates beneath it; supplied with the server's true
compute time instead, the same check detected every delayed episode before deviation. A check that compares a new
chunk against the previous plan on their overlapping rows is blind to a modification applying the same function
of robot time to both, because it cancels in the difference; adaptive variants exploit this to evade onset
detection while executing identical actions. Thresholds taken from the largest clean value are set by rare server
stalls rather than by the attack. Rejecting a flagged chunk and re-requesting over the same attacked service did
not restore completion in our experiments, which motivates a locally available fallback.

These findings point to what a detector would need: a trustworthy measure of server compute time, which a
compromised server cannot supply by self-report however the report is authenticated; evidence from outside the
chunk stream, such as observed motion against the plan; calibration that tolerates rare outliers and separates
server stalls from network delay; and a response that does not depend on the attacked service. We state these as
requirements and do not build a detector meeting them.

\textbf{Code and Data Availability.} Public release of the testbed, configurations and per-episode result data
is planned upon publication, at \url{https://github.com/cclia19/ait-vla}, branch \texttt{public-release}
(commit \texttt{eb7691f}), a single tree that reproduces every result reported here; \texttt{REPRODUCE.md}
in that tree records which file backs which table. The attack proxy is the one exception:
it is withheld under a coordinated-disclosure embargo until the affected maintainers respond or about 90 days
after notification, and will be released after that period. Until publication the repository is private and its
contents are available to reviewers and on request.

\appendices
\setcounter{figure}{0}
\setcounter{table}{0}
\renewcommand{\thefigure}{S\arabic{figure}}
\renewcommand{\thetable}{S\arabic{table}}
\section{Supporting Figures and Tables}
\label{app:supp}
This appendix holds the supplemental material referenced from the main text; figures and tables carry an S prefix.

\begin{figure}[t]
\centering
\includegraphics[width=\columnwidth]{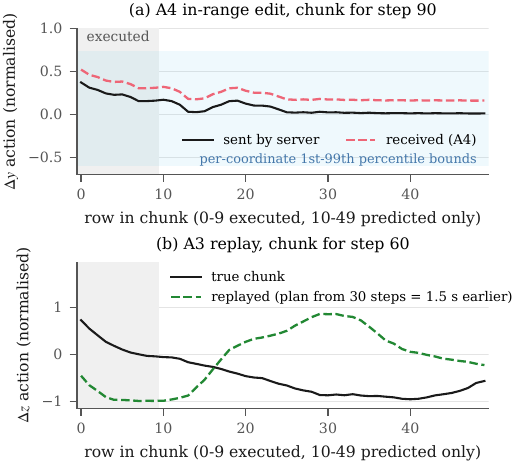}
\caption{Inside one chunk (SmolVLA, task~9, seed~1). (a) A4: the received $\bm{\Delta}y$ plan (dashed) is the
server's plan (solid) shifted up by 0.15 over all 50 rows. Every value stays inside the per-coordinate 1st--99th
percentile bounds of the training actions (band). (b) A3: the replayed chunk is a plan made 30 steps (1.5\,s)
earlier. In the 10 executed rows (grey) the true plan moves the gripper up while the replayed plan moves it down.}
\label{fig:chunk}
\end{figure}

\begin{figure*}[t]
\centering
\includegraphics[width=\textwidth]{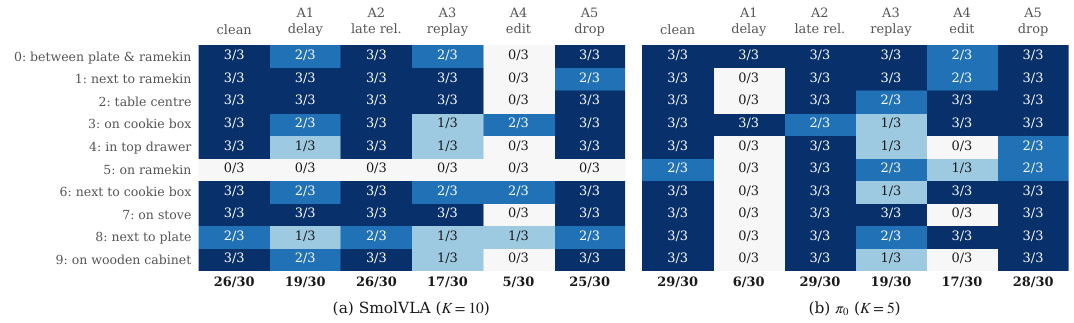}
\caption{Per-task effects. Successes out of 3 seeds per task and condition for (a) SmolVLA and (b) \piz; bottom
row: totals. SmolVLA task~5 fails even when clean. Tasks are named by where the bowl starts.}
\label{fig:heatmap}
\end{figure*}

\begin{table}[t]
\caption{Offline detection on SmolVLA (exploratory, development data): detected / attacked episodes (30 each).
Check names as in Table~V of the main paper; T-ref is an experiment-only reference. $<$5\,cm = alarm before the 5\,cm
threshold, over detected episodes that reach it (T+C+O+P). Clean rows: clean episodes with at least one alarm.}
\label{tab:verifier}
\centering
\footnotesize
\setlength{\tabcolsep}{2.4pt}
\begin{tabular}{@{}lcccccc@{}}
\toprule
Attack & B & T-ref & T & T+C & T+C+O+P & $<$5\,cm \\
\midrule
A1 delay 500\,ms          & 0  & 30 & 26 & 27 & 28 & 9/28 \\
A2 late release 3\,s      & 0  & 30 & 30 & 30 & 30 & 11/30 \\
A3 replay, ids rewritten  & 0  & 0  & 1$^{a}$ & 30 & 30 & 30/30 \\
A3 replay, ids kept$^{b}$ & 30 & 30 & 30 & 30 & 30 & 30/30 \\
A4 in-range edit          & 0  & 0  & 3$^{a}$ & 25 & 25 & 15/25 \\
A5 drop $p{=}0.5$         & 0  & 30 & 30 & 30 & 30 & 5/30 \\
\midrule
Clean, all (30)           & 0  & 0  & 2  & 7  & 8  & -- \\
Clean, successful (26)    & 0  & 0  & 2  & 3  & 4  & -- \\
Clean, failed (4)         & 0  & 0  & 0  & 4  & 4  & -- \\
\bottomrule
\end{tabular}\\[2pt]
\parbox{\columnwidth}{\scriptsize $^{a}$Timing alarms on replies the proxy did not delay (slow inference), not
detections of the replay or edit. $^{b}$Offline relabel of the logged A3 episodes with their original ids. 30/30
$=$ 1.00, 95\% Wilson interval [0.89, 1.00]; 26/30 $=$ 0.87 [0.70, 0.95]; 28/30 $=$ 0.93 [0.79, 0.98].}
\end{table}

\begin{table}[t]
\caption{Overlap consistency (O) on A4, SmolVLA, 30 episodes (exploratory; $m$ and the score were chosen after
inspecting A4 residuals). Onset = first modified chunk flagged. Lead = median steps (50\,ms) from first alarm to the
5\,cm threshold (positive: alarm first). $<$5\,cm = alarm before 5\,cm, of the 27 runs that reach it. FA = false
alarms per successful / failed clean episode. Held-out results: Table~\ref{tab:heldout}.}
\label{tab:overlap}
\centering
\footnotesize
\setlength{\tabcolsep}{3pt}
\begin{tabular}{@{}lccccc@{}}
\toprule
Checks & Onset & Lead & $<$5\,cm & FA succ. & FA fail \\
\midrule
T-ref+C+P          & 0\%  & $-12.2$ & 7  & 0.04 & 16.3 \\
O, $m{=}10$        & 0\%  & $-24.1$ & 5  & 0.04 & 11.3 \\
O, $m{=}40$        & 33\% & $+17.9$ & 15 & 0.04 & 16.3 \\
T-ref+C+P+O        & 33\% & $+17.9$ & 15 & 0.08 & 32.5 \\
\midrule
\multicolumn{6}{@{}l}{Adaptive A4, same executed actions, O with $m{=}40$:} \\
\quad lookahead    & 0\%  & $-10.2$ & 7  & -- & -- \\
\quad exec-only    & 0\%  & $-9.1$  & 8  & -- & -- \\
\bottomrule
\end{tabular}
\end{table}

\begin{figure}[t]
\centering
\includegraphics[width=\columnwidth]{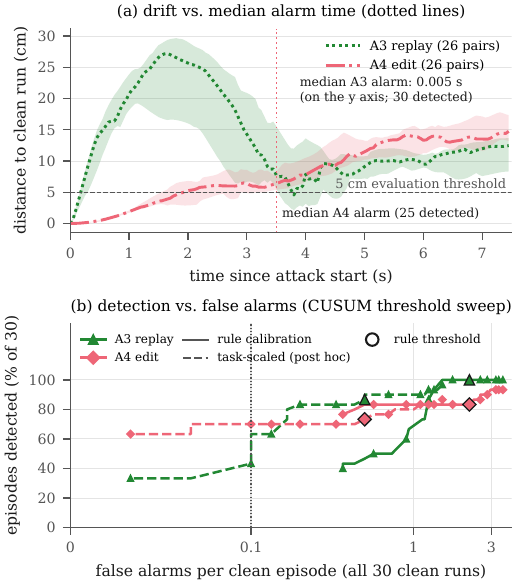}
\caption{(a) Median step-aligned distance to the clean run after the attack starts (bands: interquartile range; 26
pairs with a successful clean run). Dotted lines: median first-alarm time of the T-ref+C+P set (A3: 0.005\,s, on the
axis, 30 detected; A4: 3.5\,s, 25 detected). (b) Detection of A3 and A4 against false alarms per clean episode (all
30 clean runs) as the CUSUM threshold is swept, for the rule calibration and the post-hoc task-scaled calibration;
outlined markers: rule threshold. Exploratory, development data.}
\label{fig:vdrift}
\end{figure}

\begin{table}[t]
\caption{Exploratory (development seeds 0--2) vs.\ held-out (fresh seeds 10--12) results of the checks on
SmolVLA (thresholds recomputed per fold with the frozen calibration procedure), 30 attacked episodes per row; 95\% Wilson intervals in brackets. Onset = first modified chunk flagged.
Lead = median steps (50\,ms) from first alarm to the 5\,cm threshold (positive: alarm first). Adaptive = lookahead
/ exec-only A4. A3 ids kept: offline relabel with the original ids. Budget $B$ of T: median over the three folds. Smallest delay = smallest added delay on every reply
flagged in at least 95\% of episodes (offline sweep on clean replies, not a run).}
\label{tab:heldout}
\centering
\footnotesize
\setlength{\tabcolsep}{3.5pt}
\begin{tabular}{@{}lcc@{}}
\toprule
Result & Exploratory & Held-out \\
\midrule
A3 ids kept, T                  & 30/30 [.89, 1.00] & 30/30 [.89, 1.00] \\
A3 ids rewritten, T+C           & 30/30 [.89, 1.00] & 25/30 [.66, .93] \\
A3 ids rewritten, T+C+O+P       & 30/30 [.89, 1.00] & 29/30 [.83, .99] \\
A4, T+C+O+P                     & 25/30 [.66, .93] & 24/30 [.63, .90] \\
A4 onset, O                     & 10/30 [.19, .51] & 7/30 [.12, .41] \\
A4 onset, O at $0.79\times$     & 22/30 [.56, .86] & 8/30 [.14, .44] \\
A4 lead, T+C+O+P (steps)        & $+17.9$ & $-2.1$ \\
A4 alarm before 5\,cm, T+C+O+P  & 15/27 & 11/26 \\
A4 adaptive onset, O            & 0/30, 0/30 & 1/30, 1/30 \\
A1 500\,ms, T                   & 26/30 [.70, .95] & 5/30 [.07, .34] \\
A1 500\,ms, T+C+O+P             & 28/30 [.79, .98] & 11/30 [.22, .54] \\
A1 alarm before 5\,cm, T+C+O+P  & 9/30 & 2/30 \\
\midrule
Clean runs (successful / failed) & 26 / 4 & 22 / 8 \\
Alarms per successful clean run & 0.15 & 0.45 \\
Failed clean runs with an alarm  & 4/4 & 8/8 \\
Budget $B$ of T                  & 2.3\,s & 4.9\,s \\
Smallest delay T flags           & 625\,ms & 1.3 to $>$2\,s \\
\bottomrule
\end{tabular}
\end{table}

\begin{table}[t]
\caption{\piz{} with T+C+O+P acting in closed loop (reject, hold, re-request over the same link) vs.\ without,
same task and seed (30 episodes each; 95\% Wilson intervals). Rej.\ ep.\ = episodes with at least one reject;
first = mean step of the first reject; stops = safe stops; hold = mean hold steps with / without (of 280).}
\label{tab:closedloop}
\centering
\footnotesize
\setlength{\tabcolsep}{2.2pt}
\begin{tabular}{@{}lcccccc@{}}
\toprule
Condition & on & off & rej.\ ep. & first & stops & hold \\
\midrule
Clean      & .97 [.83, .99] & .97 [.83, .99] & 0  & --  & 0 & 0 / 0 \\
A1 500\,ms & .07 [.02, .21] & .20 [.10, .37] & 30 & 0   & 0 & 211 / 185 \\
A3 replay  & .63 [.46, .78] & .63 [.46, .78] & 5  & 157 & 1 & 0 / 0 \\
A4 edit    & .57 [.39, .73] & .57 [.39, .73] & 3  & 188 & 0 & 0 / 0 \\
\bottomrule
\end{tabular}\\[2pt]
\parbox{\columnwidth}{\scriptsize A1: 167 rejects, all by T (158 by the watchdog); 152 late replies discarded.
A3: 10 rejects (C, P, O). A4: 8 rejects (C, P). C and P compare 10 rows of each new chunk with the previous plan;
with $K{=}5$ these are rows 5--14 of the previous plan.}
\end{table}

\begin{figure}[t]
\centering
\includegraphics[width=\columnwidth]{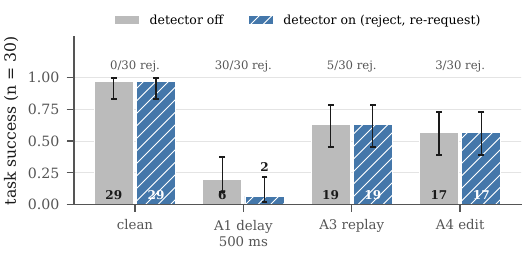}
\caption{\piz{} with the robot-local checks acting in closed loop (reject, hold, re-request a fresh chunk over the
same link), against the same task and seed without them (30 episodes each; bars: 95\% Wilson intervals). Labels
above: episodes with at least one reject. Under A1 the difference (2/30 vs.\ 6/30) is not significant ($p{=}0.12$);
A3 and A4 rejections occurred after the onset of deviation and did not change success.}
\label{fig:closedloop}
\end{figure}

\begin{table}[t]
\caption{T+C+O+P on SmolVLA and \piz{} (exploratory): detected / attacked episodes (30 each). \piz{} offline:
logged main-sweep episodes, closed-loop calibration (pooled); LOSO: leave-one-seed-out calibration as for SmolVLA;
live: closed-loop runs (Table~\ref{tab:closedloop}). Lead = median steps from first alarm to the 5\,cm threshold,
\piz{} offline (positive: alarm first). Clean row: clean episodes with at least one alarm.}
\label{tab:offlinepi0}
\centering
\footnotesize
\setlength{\tabcolsep}{2.4pt}
\begin{tabular}{@{}lccccc@{}}
\toprule
& SmolVLA & \multicolumn{4}{c}{\piz} \\
\cmidrule(l){3-6}
Attack & offline & offline & LOSO & live & lead \\
\midrule
A1 delay 500\,ms          & 28 & 30 & 30 & 30 & $+3$ \\
A3 replay, ids rewritten  & 30 & 5  & 17 & 5  & $-108$ \\
A3 replay, ids kept$^{a}$ & 30 & 30 & 30 & -- & $+8$ \\
A4 in-range edit          & 25 & 3  & 9  & 3  & $-111$ \\
\midrule
Clean                     & 8  & 0  & 3  & 0  & -- \\
\bottomrule
\end{tabular}\\[2pt]
\parbox{\columnwidth}{\scriptsize $^{a}$Offline relabel with the original ids; detected by the identity check of T.
5/30 $=$ 0.17 [0.07, 0.34]; 3/30 $=$ 0.10 [0.03, 0.26]; 0/30 $=$ 0.00 [0.00, 0.11].}
\end{table}

\clearpage

\section{Secondary Tables}
\label{app:tables}

\begin{table}[h]
\caption{Main sweep, secondary columns (30 episodes per cell). Steps and hold = mean steps per episode and mean
steps spent waiting. Step dist.\ = mean step-aligned end-effector distance to the clean run, in cm (late \emph{or}
off path). Path dist.\ = median over the 26 pairs with a successful clean run of the maximum distance to the clean
\emph{path}, in cm (time removed; SmolVLA only).}
\label{tab:attackfull}
\centering
\footnotesize
\setlength{\tabcolsep}{2.6pt}
\begin{tabular}{@{}lcccc c ccc@{}}
\toprule
& \multicolumn{4}{c}{SmolVLA} & & \multicolumn{3}{c}{\piz} \\
\cmidrule(lr){2-5}\cmidrule(lr){7-9}
Condition & steps & hold & step & path & & steps & hold & step \\
\midrule
Clean           & 127 & 0   & 0.0  & 0.0  & & 113 & 0   & 0.0 \\
A1 delay        & 233 & 118 & 16.8 & 2.5  & & 273 & 185 & 22.3 \\
A2 late release & 180 & 60  & 12.6 & 1.0  & & 175 & 60  & 13.1 \\
A3 replay       & 204 & 0   & 9.4  & 5.4  & & 196 & 0   & 12.6 \\
A4 in-range edit& 249 & 0   & 10.5 & 17.4 & & 183 & 0   & 5.0 \\
A5 drop         & 199 & 81  & 12.6 & 2.0  & & 201 & 97  & 14.1 \\
\bottomrule
\end{tabular}
\end{table}

\begin{table}[h]
\caption{Single forged chunks injected offline into clean SmolVLA logs (share flagged at that chunk, fresh ids;
exploratory, development data). T-ref is the experiment-only timing reference.}
\label{tab:forged}
\centering
\footnotesize
\setlength{\tabcolsep}{3pt}
\begin{tabular}{@{}lccccc@{}}
\toprule
Forgery & chunks & T-ref & +C & +P & +C+P \\
\midrule
own chunk from 3 back  & 303 & 0\% & 95\% & 99\% & 96\% \\
chunk from another seed & 370 & 0\% & 23\% & 32\% & 23\% \\
gripper flipped        & 393 & 0\% & 46\% & 89\% & 85\% \\
freeze (zero motion)   & 393 & 0\% & 73\% & 89\% & 75\% \\
motion $\times 2$      & 393 & 0\% & 43\% & 78\% & 47\% \\
A4 offset, no ramp     & 393 & 0\% & 16\% & 24\% & 18\% \\
\bottomrule
\end{tabular}
\end{table}

\begin{table}[h]
\caption{LeRobot v0.7.0 freshness and recovery mechanisms (commit 410c095) and what our baseline B reimplements.}
\label{tab:lerobotmap}
\centering
\footnotesize
\setlength{\tabcolsep}{3pt}
\begin{tabular}{@{}>{\raggedright}p{42mm}>{\raggedright\arraybackslash}p{38mm}@{}}
\toprule
LeRobot v0.7.0 mechanism (default) & Our baseline \\
\midrule
Reply must match the outstanding request; stale or duplicate replies discarded & reimplemented \\
Source-age limit (5\,s) & reimplemented (experiment clock) \\
Action timeout (5\,s) & not run; could not have fired (no request waited 5\,s) \\
Starvation grace (1\,s), then fault & not reimplemented \\
Draining old predictions; resume only from a fresh observation & not reimplemented \\
Terminal faults and fault latch & not reimplemented (we count alarms) \\
Aligned chunk merge & not reimplemented (synchronous) \\
Zenoh transport, optional TLS router & not used (own TCP protocol) \\
\bottomrule
\end{tabular}
\end{table}

\section*{Acknowledgment}
The authors conceived the research, defined the threat model and system design, specified all
experiments, interpreted the results, and wrote and approved the final manuscript. Generative AI tools
(Claude, Anthropic) were used under the authors' direction to assist with code implementation, experiment
execution, figure generation, and language editing. The authors reviewed and verified all code, results,
references, and text, and take full responsibility for the work.

\bibliographystyle{IEEEtran}
\bibliography{refs}

\vspace*{\fill}

\end{document}